\documentclass[a4paper,fleqn]{cas-sc}
\usepackage{amsmath}
\usepackage{amsfonts}
\usepackage{array}
\usepackage{textcomp}
\usepackage{stfloats}
\usepackage{url}
\usepackage{verbatim}
\usepackage{graphicx}
\usepackage{cite}
\usepackage{tabularx}  
\usepackage{ragged2e} 
\usepackage{amssymb}
\usepackage{mathtools}
\usepackage{subfigure} 
\usepackage{subcaption}
\usepackage[ruled,vlined,linesnumbered]{algorithm2e} 
\usepackage{bm} 
\usepackage{float}
\usepackage{booktabs} 
\usepackage{multirow} 

\usepackage[authoryear]{natbib}

\begin{document}
	\shorttitle{}
	\shortauthors{L. Long et~al.}
	\title[mode = title]{A two-stage MCTS framework for multi-vibrator routing and activation-time scheduling under TD rule constraints}  
	
	\author[1]{Li Long}[orcid=0000-0003-0094-8240]
	\ead{ll152230@stu.xjtu.edu.cn}
	\credit{Conceptualization, Methodology, Formal analysis, Investigation, Software, Writing-original draft}
	
	\author[1]{Chunxia Zhang}[orcid=0000-0001-9639-4507]
	\cormark[1]
	\ead{cxzhang@mail.xjtu.edu.cn}
	\credit{Formal analysis, Project administration, Supervision, Visualization, Writing-review \& editing}
	
	\author[1]{Shangyi Gao}[orcid=0009-0006-3947-5988]
	\ead{ShangyiG@stu.xjtu.edu.cn}
	\credit{Data curation, Investigation, Software, Validation}
	
	\author[1]{Jiangshe Zhang}[orcid=0000-0002-8395-1180]
	\ead{jszhang@mail.xjtu.edu.cn}
	\credit{Project administration, Supervision}
	
	\author[2]{Yan Wang}
	\ead{wangyan16@cnpc.com.cn}
	\credit{ Conceptualization, Data curation, Software}
	
	\author[2]{Long Wu}
	\ead{wulong02@cnpc.com.cn}
	\credit{Resources, Software}
	
	\address[1]{School of Mathematics and Statistics, Xi'an Jiaotong University, Xi'an, Shaanxi 710049, China}
	\address[2]{Bureau of Geophysical Prospecting INC., China National Petroleum Corporation, Zhuozhou, Hebei 072751, China}
	
	\cortext[cor]{Corresponding author.}

	\begin{abstract}
		Efficient vibrator routing and activation-time scheduling are central to improving the productivity of vibroseis acquisition. In this problem, the required temporal separation between activations depends on the spatial distance between source points, leading to tightly coupled routing and scheduling decisions. The resulting problem can be viewed as a variant of the multi-depot open vehicle routing problem with additional disjunctive constraints on activation start times. This paper investigates the multi-vibrator routing and activation-time scheduling problem in vibroseis acquisition and formulates a mixed-integer linear programming model to minimize the makespan. To address the computational complexity arising in large-scale scenarios, we develop a two-stage optimization framework. In the first stage, a constrained deterministic annealing (CDA) algorithm is used to decompose the original problem into depot-oriented and workload-balanced clusters. In the second stage, Monte Carlo tree search (MCTS) is employed to construct localized vibrator routes. To evaluate candidate routes, a TD-aware activation-time scheduling subproblem is solved, and the resulting makespan is incorporated into the MCTS reward function to guide route exploration. Experimental results on field vibroseis acquisition datasets show that the proposed framework significantly reduces both route length and completion time compared with expert-designed routes, demonstrating its effectiveness for large-scale vibroseis acquisition operations.
	\end{abstract}


	
	\maketitle
	
	\section{Introduction}
	Seismic methods provide high-resolution images of subsurface structures, enabling the delineation of deep mineral deposits and supporting critical decisions in mine planning and scheduling, as well as oil and gas resource development \citep{Seismic}. As an important seismic data acquisition technique, vibroseis acquisition has been widely used in seismic exploration because of its controllable excitation process and relatively favorable environmental sustainability \citep{VA}. Traditional vibroseis acquisition commonly relies on a single vibrator, which limits field productivity. In contrast, modern vibroseis acquisition deploys multiple vibrators to improve operational efficiency. In current field operations, dozens of vibrators may be coordinated to activate tens of thousands of source points per day. Therefore, improving the operational efficiency of multiple vibrators is essential for reducing acquisition costs and enhancing the overall efficiency of seismic exploration.
	
	In multi-vibrator vibroseis acquisition, given a set of source points, a fleet of vibrators, and their corresponding depots, each vibrator departs from its depot and sequentially performs activation tasks at assigned source points until all required source points have been served. At each source point, the vibrator emits controlled frequency sweeps into the subsurface, and the reflected signals are recorded by surface receivers and subsequently processed to reconstruct geological images. In addition to determining the visiting sequence of source points, it is also necessary to determine the activation start time at each source point. In field operations, to avoid undesirable interference among simultaneous or closely activated signals, the coordination of vibrator fleets is governed by the time-distance (TD) rule \citep{TD, TD_stepped, TD_slope, Gao2026}. This rule defines the quantitative relationship between the minimum required temporal separation (slip time) and the spatial distance (separation) between any pair of source points. Specifically, when two source points are spatially close, a sufficiently large temporal separation must be maintained to prevent harmonic interference in the recorded data. As a result, the TD rule induces a set of pairwise spatiotemporal constraints that tightly couple vibrator routing and activation-time scheduling.
	
	The dispatching and routing of vibrators in vibroseis acquisition is closely related to the vehicle routing problem (VRP) \citep{VRP_Review, VRP}. In classical VRPs, the main decision is to determine vehicle routes, while service start times are often ignored or treated as auxiliary variables constrained by customer time windows. By contrast, in multi-vibrator vibroseis acquisition, activation start times are core decision variables because they directly determine the feasibility of the TD rule and the completion time of the whole acquisition operation. For two source points affected by the TD rule, their activation start times must satisfy one of two possible temporal precedence relations, which can be naturally modeled as disjunctive constraints \citep{RTD, Traffic}. Therefore, the problem can be regarded as an integrated routing and activation-time scheduling problem with disjunctive constraints induced by TD rule requirements.
	
	The VRP and its variants have been extensively studied and successfully applied across diverse domains, including logistics, transportation, and agricultural monitoring, where they have demonstrated substantial benefits in improving efficiency and reducing costs \citep{VRP_logistics, VRP_transportation, VRP_RoboTaxi, VRP_agriculture}. Many classical VRP variants incorporate spatial or temporal constraints. For example, the vehicle routing problem with time windows (VRPTW) imposes service time restrictions at customer nodes \citep{VRPTW, MDVRPTW}, and truck driver scheduling problems introduce working hour regulations and rest requirements \citep{ILS, BidirectionalLabeling}. More recent studies have investigated spatiotemporal synchronization, such as cooperative routing of vehicles and drones, where drones must rendezvous with vehicles for charging \citep{VRP_agriculture}. Nevertheless, in most of these problems, temporal constraints are imposed by node-specific time windows, resource availability, or synchronization requirements at predetermined service locations. In contrast, the TD rule in vibroseis acquisition imposes pairwise spatiotemporal conflicts between source points, where the minimum temporal separation depends explicitly on their spatial distance. This distinctive structure makes the routing and scheduling decisions strongly coupled and introduces a challenging problem that remains underexplored in the VRP literature.
	
	Existing studies on vibroseis acquisition have mainly focused on improving operational efficiency through heuristic routing or scheduling strategies, including metaheuristics such as genetic algorithms (GA) \citep{arXiv:2508.06172,Gao2026}. However, large-scale field problems remain insufficiently studied. The main difficulty arises from the simultaneous presence of numerous source points, multiple depots, and dense TD rule constraints. If routing and scheduling are optimized separately, the resulting routes may lead to excessive waiting time or even infeasible activation schedules. Therefore, an efficient optimization framework is needed to jointly account for routing decisions and activation start times under TD rule constraints. 
	
	To address the large-scale routing and activation-time scheduling problem under TD rule constraints, we propose a deterministic annealing and scheduling in MCTS (DasMCTS) method. The proposed framework first decomposes the original large-scale problem into smaller subproblems by clustering source points subject to depot assignment and relative cluster size constraints. Each resulting cluster is then assigned to a vibrator, and the corresponding route is constructed progressively. During each localized routing stage, MCTS is employed to explore feasible route sequences in a sequential decision-making manner. To evaluate candidate routes and ensure feasibility, a TD-aware scheduling method is embedded into the route construction process. In this way, routing decisions and activation-time scheduling are coordinated during the search process. The main contributions of this paper can be summarized as follows:
	
	\begin{itemize}
		\item We formulate the multi-vibrator vibroseis acquisition problem as a multi-depot open vehicle routing problem with disjunctive constraints (MDOVRPDC). This formulation explicitly captures the coupling among vibrator routes, activation start times, and disjunctive precedence constraints.
		\item We propose a two-stage optimization framework that integrates clustering-based problem decomposition with MCTS-based route search, enabling scalable scheduling for large-scale multi-vibrator field operations.
		\item We develop a TD-aware scheduling method, termed TD-MILP-C, which is embedded into the MCTS search process to evaluate candidate routes and guide the construction of feasible and high-quality schedules.
		\item We conduct comprehensive computational experiments on real-world vibroseis acquisition datasets. The results demonstrate the effectiveness and practical applicability of the proposed DasMCTS approach.
	\end{itemize}
	
	The remainder of this paper is organized as follows. Section 2 reviews related research on VRPs. Section 3 formally defines the MDOVRPDC under TD rule constraints. Section 4 presents the proposed DasMCTS algorithm, including clustering-based task allocation, MCTS-based route construction, and TD rule-based time scheduling. Section 5 evaluates the methodology through comparative experiments on field datasets. Finally, Section 6 concludes the paper and discusses potential directions for future research.
	
	
	\section{Literature review}
	\subsection{Solution methods for VRPs}
	The primary objective of VRPs \citep{VRP_Review, VRP} is to determine optimal routes for serving a set of nodes while satisfying various operational constraints. Exact methods, such as branch-and-cut-and-price algorithms \citep{Branch-and-cut, CG}, guarantee optimality for small-scale instances but become computationally prohibitive as the problem size increases. This limitation has motivated the development of heuristic and metaheuristic methods that seek a balance between solution quality and computational efficiency for large-scale problems. 
	
	Classical metaheuristics, including simulated annealing and tabu search, have been widely applied to capacitated VRPs \citep{SA_VRP}. Genetic algorithms (GAs) enhanced with neighborhood search techniques have also shown competitive performance \citep{GA_VRP}. Hybrid strategies, such as the combination of particle swarm optimization (PSO) and GA \citep{GA_PSO}, have been developed to improve global exploration and local exploitation. For multi-depot VRPs, ant colony optimization methods combined with modified $k$-Opt local search have demonstrated effectiveness \citep{Adaptive_ACO_MDVRP}. In addition, specialized routing heuristics, such as LKH-3 \citep{LKH_3}, derived from the Lin-Kernighan framework \citep{LKH}, and subpath optimization methods such as POPMUSIC \citep{POPMUSIC}, can produce high-quality solutions with relatively low empirical complexity for large-scale static routing problems. Despite their effectiveness, these methods are mainly designed for routing problems in which route quality can be evaluated directly by distance or travel time. They are less straightforward to apply when route decisions must be evaluated together with time scheduling subproblems in large-scale vibroseis acquisition problems. Therefore, the considered problem requires a solution method that can construct routes sequentially while incorporating scheduling feedback during the search process.
	
	MCTS provides a natural framework for such sequential decision-making problems. By balancing exploration and exploitation through tree search and simulation, MCTS has demonstrated strong performance across diverse domains \citep{AlphaGo, M-walk}. Recent studies have extended MCTS to routing and coordination problems, including energy-aware path planning for dynamic UAV-aided wireless systems, decentralized multi-robot exploration, and constrained multi-agent pathfinding in partially observable environments \citep{MCTS_DUAV, MATS_LP}. In the VRP domain, MCTS has also been applied to hybrid fleet capacitated routing problems \citep{HF_CVRP}. Although MCTS may underperform compared to specialized heuristics such as LKH-3 on classical static VRPs \citep{SoftDist}, its ability to evaluate partial solutions through simulation makes it suitable for routing problems with strong sequential and scheduling dependent structures.
	
	\subsection{Constraint modeling in VRPs}
	Constraint modeling in VRPs has evolved significantly from foundational constructs such as time windows. \citet{Review_Constraints} systematically categorized major VRP variants using formal mathematical modeling. With increasing attention to practical applications, more realistic operational constraints have been incorporated into VRP models, including time windows, pallet loading requirements, and other industry-specific restrictions \citep{Realistic_Constraints}. For example, electric VRPs incorporate battery and charging constraints, which require the joint optimization of vehicle routes and charging decisions \citep{RkDS}. In home health care routing and scheduling, various soft temporal dependency constraints have been considered to describe service synchronization, precedence relations, and soft time requirements \citep{ILS}. Dynamic VRPs further introduce uncertainty-related constraints, such as stochastic demands and time-varying traffic conditions \citep{2E_VRP, DTSP}. 
	
	Recent studies have increasingly focused on the interaction between spatial and temporal decisions. Spatiotemporal distance metrics have been used for node clustering in VRPTW \citep{Spatiotemporal_VRPTW} and multi-depot green VRP (MDGVRP) \citep{HGAVNS_TS}. Route spatiotemporal decomposition has been applied to estimate travel times and emissions \citep{IMOACO-VNS}. Other studies have investigated coordinated scheduling across heterogeneous vehicle systems. For instance, \citet{E-LBBD} studied the coordinated scheduling of suspended monorail vehicles and automated guided vehicles by considering overlapping dwell times on shared track-lane units. \citet{VNSTSG} proposed a cooperative vehicle-drone routing problem with pre-reconnaissance, where temporal and spatial synchronization between vehicles and drones must be jointly considered. Despite these advancements, most existing constraints are imposed by node-specific time windows or synchronization requirements at predetermined locations. In contrast, the TD rule in vibroseis acquisition induces a different type of spatiotemporal constraint: the minimum temporal separation between two source-point activations is determined by the spatial distance between the corresponding source points. Thus, temporal feasibility is not fixed in advance at each node, but depends on pairwise spatial relationships among source points and on the activation start times generated by multiple vibrator routes. This disjunctive structure motivates the modeling and algorithmic design of this study.
	
	\section{Problem description}
	This section formally defines the MDOVRPDC. We first introduce the problem setting and explain the TD rule, which couples spatial separation and activation-time scheduling in vibroseis acquisition. We then present the corresponding mixed-integer linear programming formulation. The following assumptions are adopted throughout this study: first, vehicle capacity, customer demand, and energy costs are not considered; second, all source points and depots are represented by their two-dimensional projected coordinates, while altitude variations and terrain obstacles are neglected; and third, the activation duration at each source point and the travel speed of each vibrator are assumed to be constant.
	
	\subsection{Problem statement}
	\begin{figure}
		\centering
		\subfigure[Example of a three-vibrator routing problem]{
			\includegraphics[width=0.4\linewidth]{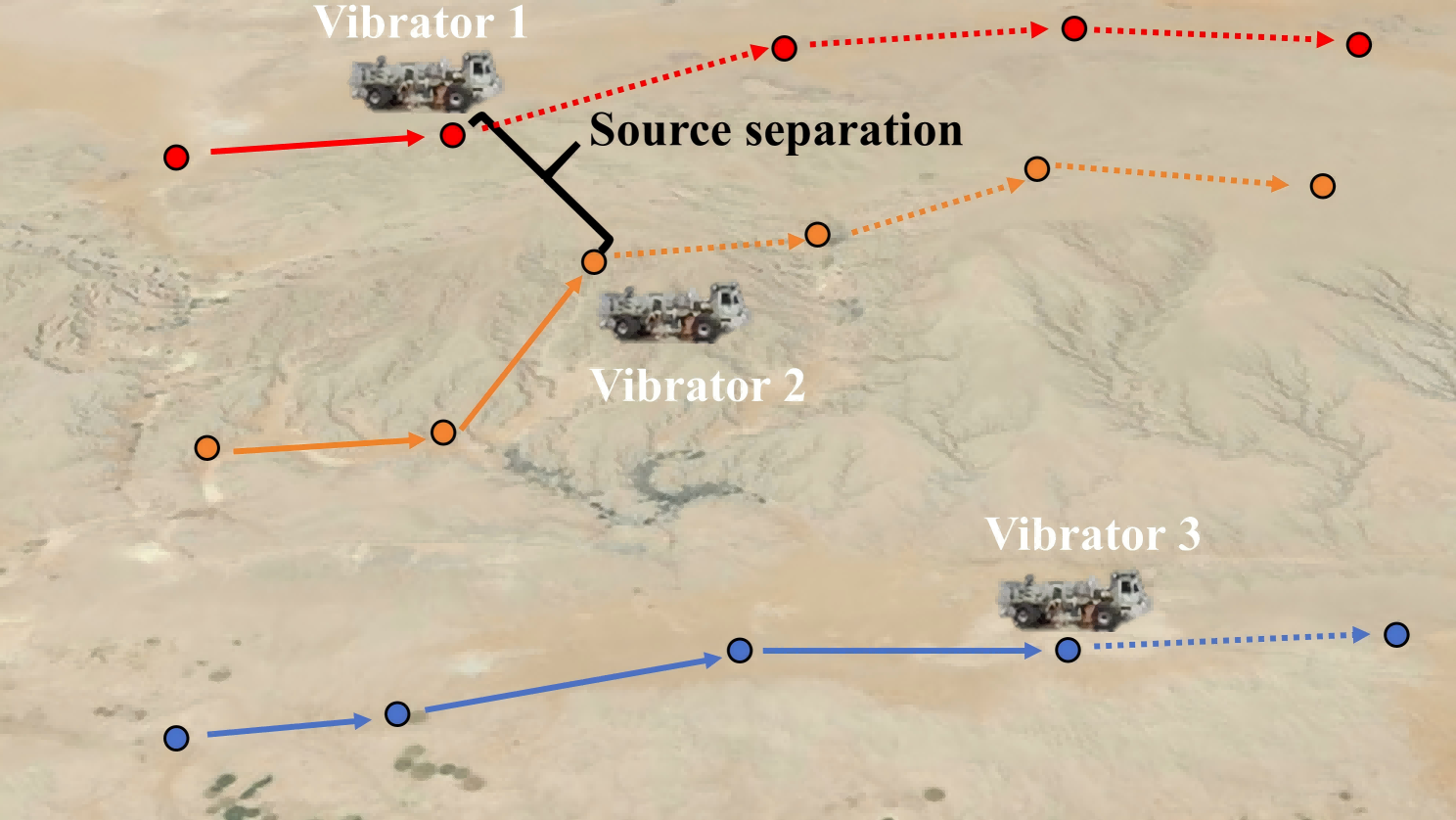}
			\label{fig_example_a}
		}
		\subfigure[Schematic of vibrator activation start times]{
			\includegraphics[width=0.25\linewidth]{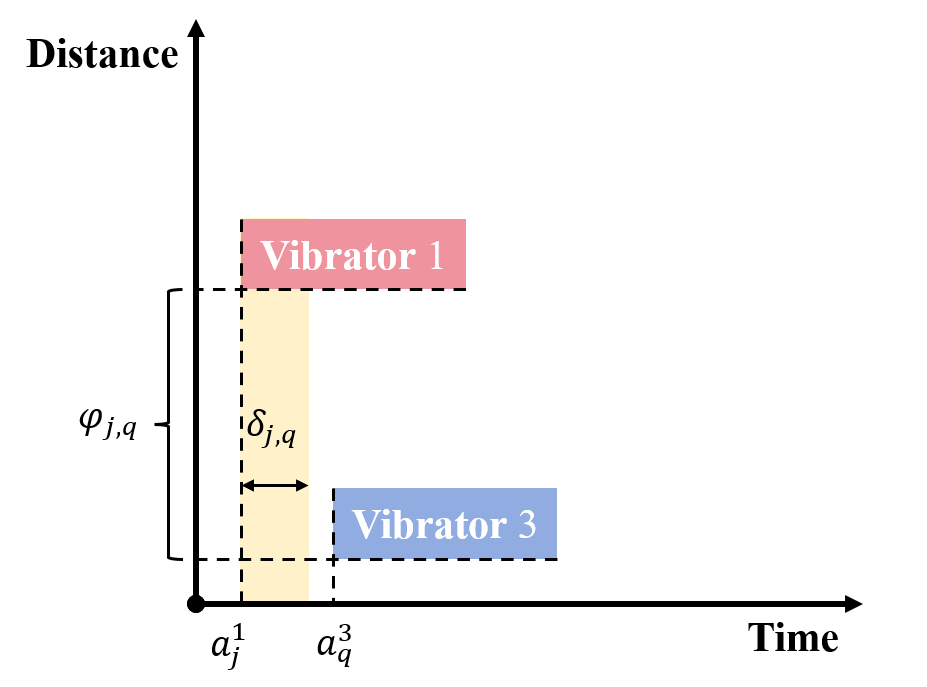}
			\includegraphics[width=0.25\linewidth]{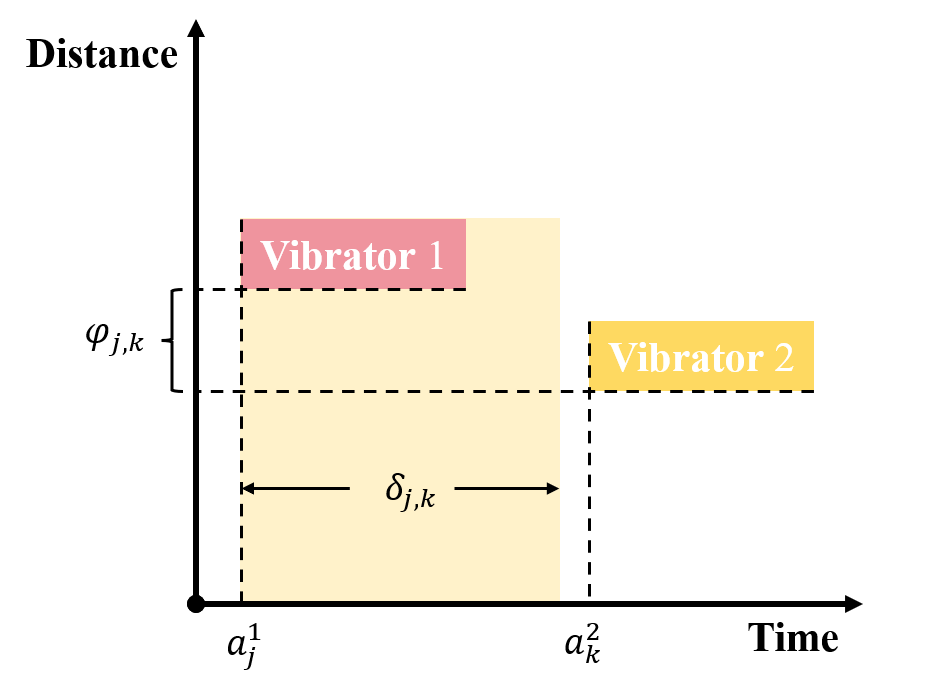}
			\label{fig_example_b}
		}
		\caption{Illustration of the multi-vibrator routing and activation-time scheduling problem under the TD rule. (a) An example of a three-vibrator routing problem, where vertices represent source points and directed edges denote vibrator travel routes. When two vibrators arrive at spatially close source points nearly simultaneously, and these two points are governed by the TD rule, one vibrator must wait for the other to ensure that the activation-time interval exceeds the required threshold. (b) Schematic of vibrator activation start times, where the activation-time interval between any pair of source points must exceed a minimum value determined by their spatial distance. The activation start time $a_{q}^{3}$ of vibrator 3 must occur at least $\delta_{j,q}$ time units after $a_{j}^{1}$, where $\delta_{j,q}$ is determined by the spatial distance $\varphi_{j,q}$.}
		\label{fig_example}
	\end{figure}
	
	The MDOVRPDC considers a set of $m$ vibrators $\mathcal{V}=\left\{V_1, V_2, \ldots, V_m\right\}$, a set of depots $\mathcal{D}=\left\{d_{1}, d_{2},\ldots,d_{m}\right\}$, and a set of $n$ predetermined source points $\mathcal{X}=\left\{x_{1},\ldots,x_{n}\right\}$ with known two-dimensional coordinates. Each vibrator $V_{i}$ departs from its depot $d_{i}$, sequentially visits a subset of assigned source points, and terminates at a virtual terminal node $x_{n+1}$. The virtual terminal node is introduced to represent the open route structure, meaning that vibrators are not required to return to their depots after completing their assigned tasks. To facilitate the formulation, let $\mathcal{Q}=\mathcal{D}\cup\mathcal{X}$ denote the set of nodes, including depots and source points.
	
	The goal of the MDOVRPDC is to determine both the route of each vibrator and the activation start time at each source point. Suppose that source point $x_{j}\in\mathcal{X}$ is activated by vibrator $V_{i}$, and its activation start time is denoted by $a_{j}^{i}$. For two source points $x_{j}$ and $x_{k}$ activated by vibrators $V_{i}$ and $V_{p}$, respectively, the TD rule can be represented by the following disjunctive constraint:
	\begin{equation}
		\left(a_{j}^{i}-a_{k}^{p}\geq \delta_{j,k}\right) \bigvee \left(a_{k}^{p}-a_{j}^{i}\geq \delta_{j,k}\right),
	\end{equation}
	where $\delta_{j,k}$ denotes the minimum activation-time interval required between source points $x_{j}$ and $x_{k}$. This disjunction consists of two alternative precedence constraints on the activation start time variables, indicating that one of the two activations must occur sufficiently later than the other. Fig. \ref{fig_example} illustrates the main challenge of the integrated routing and activation-time scheduling problem under TD rule constraints. 
	
	In vibroseis acquisition, the required minimum interval $\delta_{j,k}$ is determined by the spatial distance between source points $x_{j}$ and $x_{k}$. The next subsection introduces the TD rule in detail and specifies the relationship between the required temporal separation and the spatial distance.

	\subsection{TD rule}
	\begin{figure}
		\centering
		\subfigure[Stepped TD rule]{
			\includegraphics[width=0.3\linewidth]{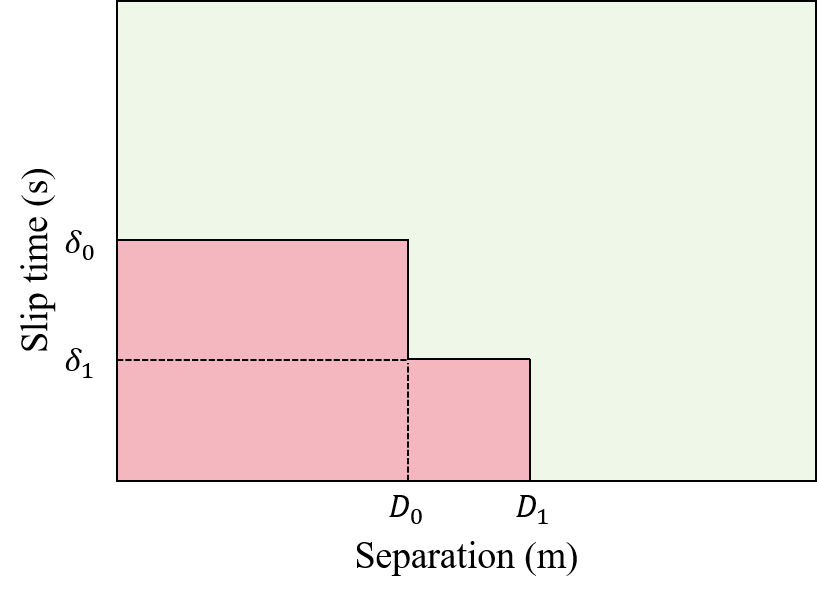}
		}
		\subfigure[Slope TD rule]{
			\includegraphics[width=0.3\linewidth]{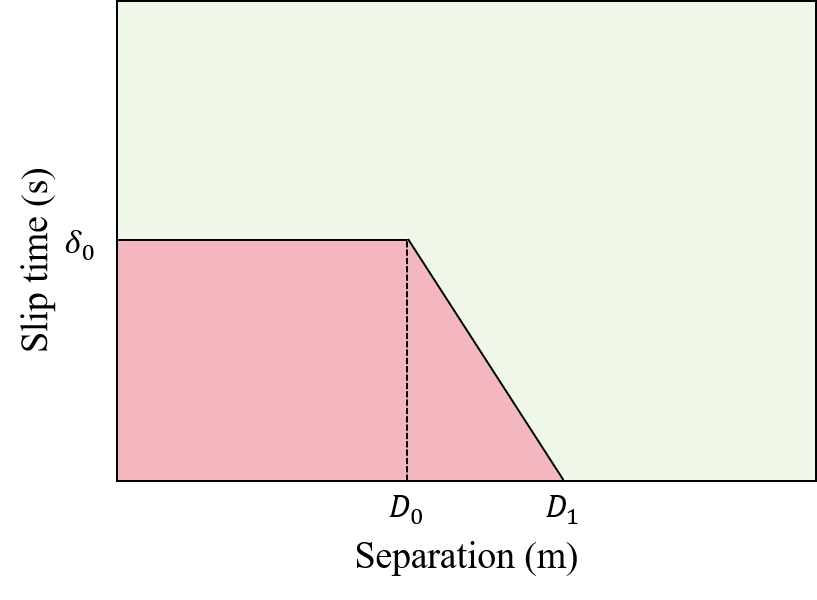}
		}
		\caption{Spatiotemporal operating regions governed by different TD rules. The green region represents feasible operations where the TD criterion is naturally satisfied, whereas the red region denotes operations that require additional waiting time to satisfy the minimum slip time requirement.}
		\label{fig_TD}
	\end{figure}
	
	In vibroseis acquisition, the slip-sweep acquisition technique \citep{Slip_sweep} improves operational efficiency by allowing temporal overlap among vibrator operations. However, when two spatially close source points are activated within a short time interval, cross-harmonic noise may be introduced into the recorded data. Therefore, a TD rule is required to regulate the relationship between spatial separation and temporal separation. 
	
	The TD rule \citep{TD_stepped} formalizes this relationship through a piecewise-defined function that partitions the spatiotemporal space into feasible and infeasible regions, as illustrated in Fig. \ref{fig_TD}. Here, separation refers to the distance between two source points, and slip time refers to the time interval between their activation start times. Two commonly used TD rules are the stepped TD rule and the slope TD rule.
	
	The stepped TD rule \citep{TD_stepped} imposes fixed operational thresholds. It requires a minimum slip time $\delta_{0}$ when the separation between two source points is below a given threshold, and it allows unrestricted operations when the separation is sufficiently large. Although this rule is simple and easy to implement, it has two limitations. First, abrupt transitions may occur when the separation is close to the threshold $D_{0}$. Second, a uniform slip time requirement is imposed over a wide range of separations, which may lead to unnecessary waiting time and reduce acquisition efficiency. To address these limitations, the slope TD rule \citep{TD_slope} introduces a continuous transition between constrained and unconstrained operating regions.
	
	The slope TD rule defines the minimum required slip time as a piecewise linear function of the source point separation:
	\begin{equation}
		\label{eq_td}
		\begin{aligned}
			\delta(D) = \begin{cases}
				\delta_{0}, & D < D_{0} \\
				\frac{(D_{1}-D)\delta_{0}}{D_{1}-D_{0}}, & D_{0} \leq D \leq D_{1} \\
				0, & D > D_{1}
			\end{cases},
		\end{aligned}
	\end{equation}
	where $D$ denotes the spatial separation between two source points, $D_{0}$ and $D_{1}$ are distance thresholds, and $\delta_{0}$ is the maximum required slip time. This formulation allows the required slip time to decrease continuously as the separation increases within the critical interval $[D_{0}, D_{1}]$, reflecting the gradual attenuation of harmonic interference. The slope TD rule consists of three operational phases: a strictly constrained phase for $D<D_{0}$, an adaptive transition phase for $D_{0}\leq D\leq D_{1}$, and an unconstrained phase for $D>D_{1}$. In this study, the three-stage slope TD rule is adopted to model distance-dependent temporal constraints among source points.
	
	Thus, the TD rule requires either sufficient spatial separation or sufficient temporal separation between two activations. Since source point locations are fixed in the routing problem, TD rule feasibility is mainly achieved by optimizing activation start times and inserting waiting times into vibrator schedules. This creates a strong coupling between route construction and activation start time scheduling.
	
	\subsection{Problem formulation} 
	The problem requires solving two interdependent subproblems simultaneously: partitioning $\mathcal{X}$ into $m$ mutually exclusive subsets, and determining the route and activation schedule for each vibrator through its assigned source points while satisfying all TD rule constraints. To facilitate the formulation, Table \ref{tab_notation} lists the notations, including sets, parameters, and decision variables. 
	
	\begin{table}
		\centering
		\caption{Notations.}
		\label{tab_notation}
		\resizebox{\columnwidth}{!}{
			\begin{tabular}{@{}ll@{}}
				\toprule
				Sets & \\
				$\mathcal{V}$ & Set of vibrators. \\
				$\mathcal{D}$ & Set of depots. \\
				$\mathcal{X}$ & Set of source points. \\
				$\mathcal{Q}$ & Set of nodes, where $\mathcal{Q}=\mathcal{D}\cup\mathcal{X}$. \\ 
				\midrule
				Parameters & \\
				$m$ & Number of vibrators. \\
				$n$ & Number of source points. \\
				$v$ & Constant travel speed of each vibrator. \\
				$T_{a}$ & Constant activation duration at each source point. \\
				$\varphi_{j,k}$ & Spatial distance between node $x^{n}_{j}$ and node $x^{n}_{k}$. \\
				$\delta_{j,k}$ & Minimum activation-time interval required by the TD rule for source points $x_{j}$ and $x_{k}$. \\
				$M$ & A sufficiently large positive constant used in the big-M formulation. \\
				\midrule 
				Decision Variables & \\
				$x_{j,k}^{i}$ & Binary variable equal to 1 if vibrator $V_{i}$ travels directly from node $x^{n}_{j}$ to node $x^{n}_{k}$, and 0 otherwise. \\
				$x_{j,k}^{i,p}$ & Binary variable equal to 1 if vibrator $V_{i}$ activates source point $x_{j}$ before vibrator $V_{p}$ activates source point $x_{k}$, and 0 otherwise. \\
				$a_{j}^{i}$ & Continuous variable denoting the activation start time of vibrator $V_{i}$ at source point $x_{j}$. \\
				$z$ & Makespan of the multi-vibrator acquisition operation. \\
				\bottomrule
			\end{tabular}
		}
	\end{table}
	
	The objective is to minimize the makespan, i.e., the maximum completion time among all vibrators. The model for the considered problem is formulated as follows:
	\begin{align}
		& \min ~z, & & \label{eq_formulation}
		\\
		& \text{s.t.} & & \nonumber
		\\
		& \text{Routing constraints:} & & \nonumber
		\\
		& \sum_{x_j\in\mathcal{X}}x_{d_i,j}^{i}=1,
		& & \forall V_i\in\mathcal{V}, \label{constraint_route_1}
		\\
		& \sum_{x_j\in\mathcal{X}}x_{j,n+1}^{i}=1,
		& & \forall V_i\in\mathcal{V}, \label{constraint_route_2}
		\\
		& \sum_{i\in\mathcal{V}}\sum_{x^{n}_{j}\in\mathcal{Q},\ j\neq k}x_{j,k}^{i}=1,
		& & \forall x_k\in\mathcal{X}, \label{constraint_route_3}
		\\
		& \sum_{x_k\in\mathcal{X}\cup\{x_{n+1}\},\ j\neq k}x_{j,k}^{i}
		=
		\sum_{x^{n}_{l}\in\mathcal{Q}, \ l\neq j}x_{l,j}^{i},
		& & \forall V_i\in\mathcal{V},~\forall x_j\in\mathcal{X}, \label{constraint_route_4}
		\\
		& \text{Time constraints:} & & \nonumber
		\\
		& a_{j}^{i} \geq \frac{\varphi_{d_i,j}}{v}-(1-x_{d_i,j}^{i})M,
		& & \forall V_i\in\mathcal{V},~\forall x_j\in\mathcal{X}, \label{constraint_time_1}
		\\
		& a_{k}^{i} \geq a_{j}^{i}+T_a+\frac{\varphi_{j,k}}{v}-(1-x_{j,k}^{i})M,
		& & \forall V_i\in\mathcal{V},~\forall x_j,x_k\in\mathcal{X},~j\neq k, \label{constraint_time_2}
		\\
		& x_{j,k}^{i,p}\leq \sum_{x^{n}_{l}\in\mathcal{Q},\ l\neq j}x_{l,j}^{i},
		& & \forall V_i,V_p\in\mathcal{V},~i\neq p,~\forall x_j,x_k\in\mathcal{X},~j\neq k, \label{constraint_time_3}
		\\
		& x_{j,k}^{i,p}\leq \sum_{x^{n}_{l}\in\mathcal{Q},\ l\neq k}x_{l,k}^{p},
		& & \forall V_i,V_p\in\mathcal{V},~i\neq p,~\forall x_j,x_k\in\mathcal{X},~j\neq k, \label{constraint_time_4}
		\\
		& x_{j,k}^{i,p}+x_{k,j}^{p,i}\leq 1,
		& & \forall V_i,V_p\in\mathcal{V},~i\neq p,~\forall x_j,x_k\in\mathcal{X},~j\neq k, \label{constraint_time_5}
		\\
		& x_{j,k}^{i,p}+x_{k,j}^{p,i}
		\geq
		\sum_{x^{n}_{l}\in\mathcal{Q},\ l\neq j}x_{l,j}^{i}
		+
		\sum_{x^{n}_{l}\in\mathcal{Q},\ l\neq k}x_{l,k}^{p}
		-1,
		& & \forall V_i,V_p\in\mathcal{V},~i\neq p,~\forall x_j,x_k\in\mathcal{X},~j\neq k, \label{constraint_time_6}
		\\
		& a_{k}^{p} \geq a_{j}^{i}+\delta_{j,k}-(1-x_{j,k}^{i,p})M,
		& & \forall V_i,V_p\in\mathcal{V},~i\neq p,~\forall x_j,x_k\in\mathcal{X},~j\neq k, \label{constraint_time_7}
		\\
		& a_{j}^{i} \geq a_{k}^{p}+\delta_{j,k}-(1-x_{k,j}^{p,i})M,
		& & \forall V_i,V_p\in\mathcal{V},~i\neq p,~\forall x_j,x_k\in\mathcal{X},~j\neq k, \label{constraint_time_8}
		\\
		& z\geq a_{j}^{i}+T_a,
		& & \forall V_i\in\mathcal{V},~\forall x_j\in\mathcal{X}. \label{constraint_time_9}
	\end{align}
	Constraints \eqref{constraint_route_1} and \eqref{constraint_route_2} define the open-route structure. Specifically, vibrator $V_{i}$ departs from its corresponding depot $d_{i}$ and terminates at the virtual terminal node $x_{n+1}$. Constraint \eqref{constraint_route_3} ensures that each source point is visited exactly once by one vibrator. Constraint \eqref{constraint_route_4} enforces flow conservation for each visited source point, meaning that if a vibrator visits a source point, it must also leave that source point either to another source point or to the virtual terminal node. Constraints \eqref{constraint_time_1} and \eqref{constraint_time_2} define the temporal propagation along vibrator routes. Constraint \eqref{constraint_time_1} sets the earliest activation start time for the first source point visited by a vibrator according to the travel time from its depot. Constraint \eqref{constraint_time_2} ensures that if vibrator $V_i$ travels directly from source point $x_j$ to source point $x_k$, then the activation at $x_k$ cannot start earlier than the activation at $x_j$ plus the activation duration and travel time. Constraints \eqref{constraint_time_3}--\eqref{constraint_time_6} define the activation order between source points served by different vibrators. Specifically, $x_{j,k}^{i,p}$ can take the value 1 only when source point $x_j$ is served by vibrator $V_i$ and source point $x_k$ is served by vibrator $V_p$. When both source points are served by the corresponding vibrators, exactly one of the two possible activation orders must be selected. Constraints \eqref{constraint_time_7} and \eqref{constraint_time_8} enforce the TD rule according to the selected activation order. Constraint \eqref{constraint_time_9} defines the makespan as the maximum completion time over all activated source points. 
	
	The above formulation captures the key characteristics of the MDOVRPDC under TD rule constraints. However, due to the NP-hard nature of VRPs and the strong coupling between routing decisions and activation-time scheduling, directly solving this mixed-integer linear programming model becomes computationally intractable for large-scale vibroseis acquisition instances. To address this challenge, the following section develops an efficient heuristic framework tailored to the MDOVRPDC.
	
	\section{Proposed approach}
	The large-scale multi-depot routing and activation-time scheduling problem has a natural decomposable structure. Since each vibrator departs from its depot and serves a subset of source points, the original problem can be decomposed into a set of smaller single-depot routing subproblems. However, three key challenges must be addressed. First, an appropriate decomposition strategy is required, because the quality of the clustering scheme directly affects the subsequent routing and scheduling performance. Second, an efficient route construction method is needed for each localized routing subproblem. Third, an effective scheduling procedure is necessary to coordinate multiple vibrators and ensure temporal feasibility under the TD rule.
	
\begin{figure}
		\centering
		\includegraphics[width=0.9\linewidth]{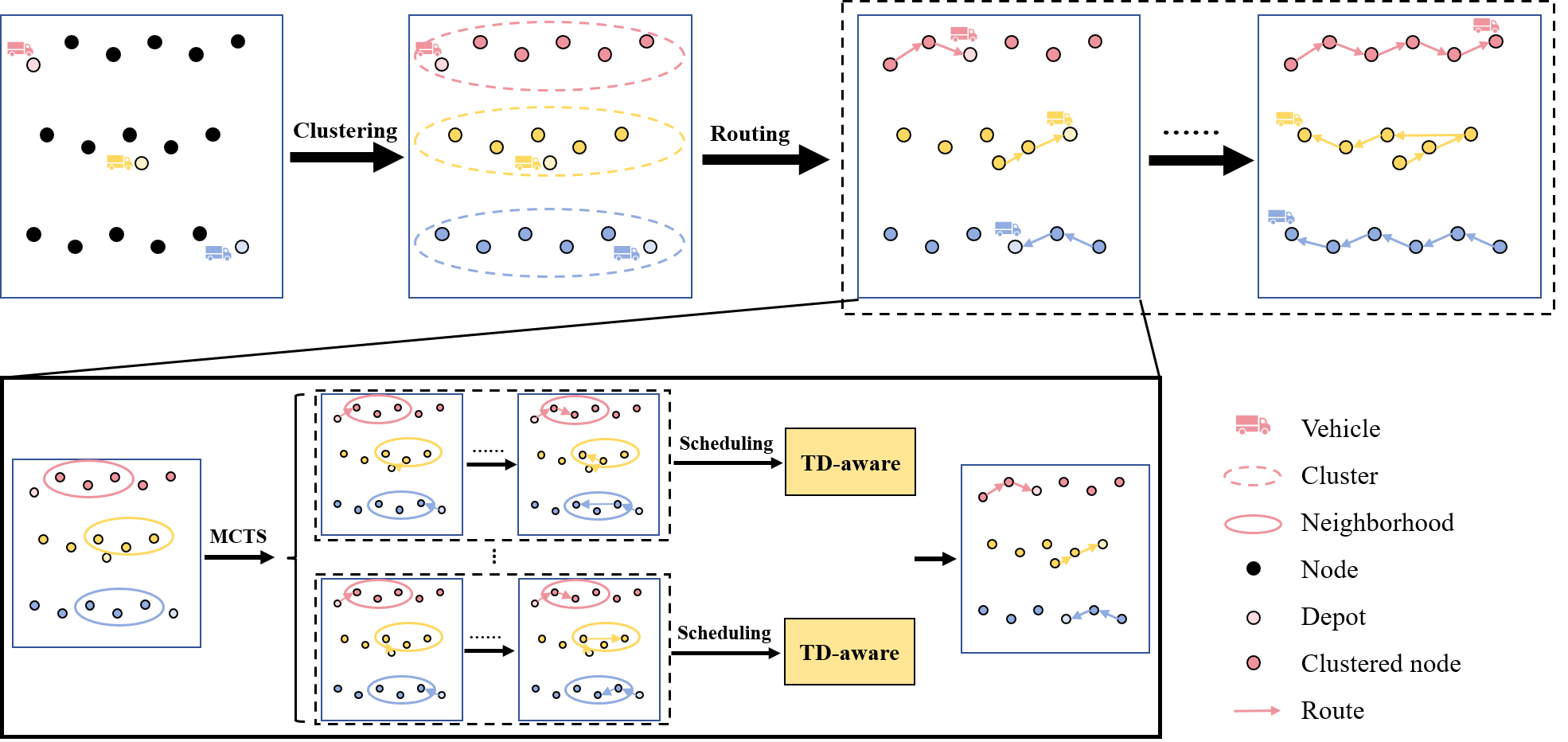}
		\caption{Framework for solving the multi-vibrator routing and activation-time scheduling problem under TD rule constraints. The source points are first clustered and assigned to individual vibrators. Then, for each vibrator, a subset of nearby candidate source points is selected, and MCTS is used to construct localized routes. The generated candidate routes are evaluated by a TD-aware scheduling procedure. This process is repeated until all source points are served.}
		\label{fig_Framework}
	\end{figure}

	To address these challenges, this section presents a deterministic annealing-based clustering and MCTS-based routing framework for large-scale multi-vibrator routing and activation-time scheduling problems with spatiotemporal constraints. The proposed framework proceeds in two sequential phases. In the first phase, a constrained deterministic annealing clustering method partitions the survey area into clusters and assigns each cluster to a vibrator, as shown in Algorithm \ref{Alg-CDA}. In the second phase, decentralized route construction is performed by MCTS for all vibrators, as shown in Algorithm \ref{Alg-MCTS}. During the MCTS procedure, a scheduling subproblem is solved to determine activation start times and evaluate candidate routes. The resulting TD-aware schedule is incorporated into the MCTS reward function, enabling conflict-aware route evaluation and guiding the search toward high-quality schedules. The overall framework is illustrated in Fig. \ref{fig_Framework}, and the complete procedure is summarized in Algorithm \ref{Alg-DasMCTS}.
	
	\begin{algorithm}
		\caption{DasMCTS for solving the multi-vibrator routing and activation-time scheduling problem.}
		\label{Alg-DasMCTS}
		\SetKwInOut{Input}{Input}\SetKwInOut{Output}{Output}
		\Input{Source points $\mathcal{X}=\left\{x_{1},\ldots,x_{n}\right\}$, depots $\mathcal{D}=\left\{d_{1},\ldots,d_{m}\right\}$\;}
		\Output{Routes $R^{(1)}, \ldots,R^{(m)}$\;}
		Initialize the view size $K_{\text{nb}}$, the planning horizon $H_{\text{roll}}\leq K_{\text{nb}}$, and the start position $d_{i}$ for each vibrator $V_i$, $i=1,2,\ldots,m$\;
		Initialize the routes $R^{(1)}=\cdots=R^{(m)}=\emptyset$\;
		Apply the CDA algorithm (Algorithm \ref{Alg-CDA}) to partition $\mathcal{X}$ into $m$ disjoint clusters $\mathcal{C}_{1}, \ldots, \mathcal{C}_{m}$\;
		\While{\text{unserved source points remain}}{
			\For{$i=1$ \KwTo $m$}{
				Select the $K_{\text{nb}}$ nearest unserved candidate source points $\mathcal{N}_{\text{nb}}^{(i)}\subset \mathcal{C}_{i}$ around the start position $d_{i}$\;
			}
			Execute MCTS (Algorithm \ref{Alg-MCTS}) on the candidate sets $\mathcal{N}_{\text{nb}}^{(i)}$ to obtain localized routes $R_{\text{loc}}^{(i)}, i=1, 2, \ldots, m$\;
			\For{$i=1$ \KwTo $m$}{
				Update the route: $R^{(i)}=R^{(i)}\| R_{\text{loc}}^{(i)}$\; 
				Remove served source points: $\mathcal{C}_{i}=\mathcal{C}_{i}\setminus R_{\text{loc}}^{(i)}$\; 
				Update the start position: $d_{i}\gets R_{\text{loc}}^{(i)}[-1]$, where $R_{\text{loc}}^{(i)}[-1]$ denotes the last source point in $R_{\text{loc}}^{(i)}$\;
			}
		}
	\end{algorithm}
	
	\subsection{Deterministic annealing for constrained clustering}
	For large-scale routing problems, directly optimizing task allocation and route construction in a unified model is computationally intractable. To address this issue, we first decompose the source points into spatially coherent clusters, with each cluster assigned to one vibrator. This decomposition transforms the original large-scale multi-depot problem into several smaller single-depot routing subproblems. 
	
	In practical vibroseis acquisition operations, the clustering procedure should consider not only spatial proximity but also depot assignment and workload balance. Specifically, each cluster is associated with a predetermined depot, and the source points assigned to a cluster should preferably be close to both the cluster center and the corresponding depot. In addition, because vibrators may have different operational conditions or departure times, uniform clustering may lead to imbalanced completion times. To address this, relative cluster size constraints are introduced to control the workload assigned to each vibrator.
	
	Formally, the spatial decomposition aims to partition the source point set $\mathcal{X}$ into $m$ mutually exclusive and collectively exhaustive clusters $\left\{\mathcal{C}_{1},\mathcal{C}_{2},\ldots,\mathcal{C}_{m}\right\}$, such that 
	\begin{equation}
		\mathcal{C}_{1}\cup \mathcal{C}_{2}\cup \cdots\cup \mathcal{C}_{m}=\mathcal{X}, \ \mathcal{C}_{i}\cap \mathcal{C}_{j}=\varnothing, \ 1\leq i,j \leq m, \ i\neq j.
	\end{equation}
	To integrate depot information into the clustering process, we define the following modified distance metric between source point $x_{i}$, cluster center $Q_{j}^{\text{clu}}$, and depot $d_{j}$:
	\begin{equation}
		\kappa(x_{i}, Q_{j}^{\text{clu}}, d_{j}) = \|x_{i}-Q_{j}^{\text{clu}}\|_{2}^{2}+\|x_{i}-d_{j}\|_{2}^{2},
	\end{equation}
	where $\|\cdot\|_{2}$ denotes the Euclidean distance. This composite metric penalizes assignments in which a source point is far from both its cluster center and its associated depot, thereby encouraging clusters to be spatially compact and depot-oriented. 
	
	The constrained clustering problem can be formulated as
	\begin{align}
		& \min\limits_{\left\{v_{i,j}\right\}_{i=1,j=1}^{n,m}} \sum\limits_{j=1}^{m} \sum\limits_{x_{i}\in \mathcal{C}_{j}}\kappa(x_{i}, Q_{j}^{\mathrm{clu}}, d_{j}), \label{eq_ODA_hard_obj}\\
		\text{s.t.} \ 
		& d_{j} \in \mathcal{C}_{j}, \ j=1,\ldots, m, \label{eq_ODA_cons_s}\\
		& \sum\limits_{i=1}^{n} v_{i,j} = n\mu_{j}, \ j=1,\ldots, m, \label{eq_ODA_cons_size}\\
		& \sum\limits_{j=1}^{m} v_{i,j} = 1, \ i=1,\ldots, n, 
		\label{eq_ODA_cons_assign}\\
		& \sum\limits_{j=1}^{m}\mu_{j}=1, \ \mu_j \geq 0, \ j=1,2,\ldots,m, 
		\label{eq_ODA_cons_mu}\\
		& \ v_{i,j} = \begin{cases}
			1, & \text{if} \ x_{i} \in \mathcal{C}_{j} \\
			0, & \text{otherwise}
		\end{cases}, \ i=1,\ldots, n, \ j=1,2,\ldots,m, \label{eq_ODA_cons_e}
	\end{align}
	where $Q_{j}^{\mathrm{clu}}$ denotes the centroid of cluster $\mathcal{C}_{j}$, $v_{i,j}$ is a binary assignment variable indicating whether source point $x_{i}$ belongs to cluster $\mathcal{C}_{j}$, and $\mu_{j}$ is the predefined relative cluster size of cluster $\mathcal{C}_{j}$. Constraint \eqref{eq_ODA_cons_s} imposes that each depot must belong to its cluster, and constraint \eqref{eq_ODA_cons_assign} ensures that each source point is assigned to exactly one cluster. Constraint \eqref{eq_ODA_cons_size} imposes the relative cluster size requirement, and constraint \eqref{eq_ODA_cons_mu} normalizes the relative cluster sizes.
	
	For unconstrained clustering, standard K-means clustering \citep{Kmeans} can partition source points into $m$ clusters. However, K-means does not explicitly account for depot assignment or workload balance. The Cop-KMeans algorithm \citep{Cop-Kmeans} extends K-means by incorporating must-link and cannot-link constraints, but it cannot directly handle relative cluster size constraints. To simultaneously account for depot-oriented clustering and relative workload balance, we adopt the deterministic annealing (DA) method \citep{DA, CDA, ODA}. By minimizing a free-energy function controlled by an annealing parameter, DA provides a flexible clustering process and reduces the risk of poor local optima.
	
	Unlike hard clustering methods, which assign each source point to exactly one cluster during the entire optimization process, soft clustering \citep{CAFCM} allows a source point to be associated with multiple clusters through assignment probabilities. Let $u_{i,j}$ denote the association probability of source point $x_{i}$ with cluster $\mathcal{C}_{j}$. The soft clustering objective corresponding to \eqref{eq_ODA_hard_obj} can be written as 
	\begin{equation}
		\min\limits_{\left\{Q_{j}^{\mathrm{clu}}\right\}_{j=1}^{m}, \mathbf{U}} \sum\limits_{j=1}^{m} \sum\limits_{i=1}^{n}u_{i,j}\kappa(x_{i}, Q_{j}^{\mathrm{clu}}, d_{j}),
		\label{eq_ODA_soft_obj}
	\end{equation}
	where $\mathbf{U}=[u_{i,j}]\in\mathbb{R}^{n\times m}$ is the association probability matrix. Traditional soft clustering methods, such as fuzzy $c$-means, may still be sensitive to initialization and hyperparameters. DA \citep{DA} introduces a temperature parameter to control the transition from soft assignments to nearly hard assignments. At high temperature, the algorithm encourages global exploration through diffuse assignment probabilities. As the temperature decreases, the assignments become sharper, and the clustering solution gradually approaches a hard partition. From a physical perspective, DA minimizes the expected distortion
	\begin{equation}
		\min\limits_{p(y|x), y} E=\sum\limits_{x}\sum\limits_{y} p(x)p(y|x)d(x,y),
	\end{equation}
	where $p(x)$ denotes the probability mass function of sample $x$, $p(y|x)$ denotes the association probability of assigning $x$ to cluster center $y$, and $d(x,y)$ denotes the squared distance between $x$ and $y$. By introducing the joint entropy, DA minimizes the free-energy function
	\begin{equation}
		F=E-TH,
	\end{equation}
	where $T$ is the system temperature and $H$ is the joint entropy defined as 
	\begin{equation}
		H=-\sum\limits_{x}\sum\limits_{y} p(x,y)\log p(x,y).
	\end{equation}
	Minimizing $F$ with respect to $p(y| x)$ yields the Gibbs distribution
	\begin{equation}
		p(y|x)=\frac{\exp\left\{-\beta d(x,y)\right\}}{\sum\limits_{y'}\exp\left\{-\beta d(x,y')\right\}},
	\end{equation}
	where $\beta=1/T$ is the annealing parameter.
	
	To solve the constrained clustering problem with depot assignment and relative cluster size constraints, we introduce an auxiliary parameter $\eta_{j}$ for each cluster. Following the deterministic annealing procedure, the association probability is given by
	\begin{equation}
		u_{i,j}
		=
		\frac{
			\eta_j\exp\{-\beta\kappa(x_{i},Q_{j}^{\mathrm{clu}},d_{j})\}
		}{
			\sum\limits_{k=1}^{m}
			\eta_k\exp\{-\beta\kappa(x_{i},Q_{k}^{\mathrm{clu}},d_{k})\}
		}.
	\end{equation}	
	The parameter $\eta_{j}$ adjusts the relative probability mass assigned to cluster $\mathcal{C}_{j}$, thereby guiding the final cluster size toward the prescribed ratio $\mu_{j}$. The complete CDA procedure for source point clustering is summarized in Algorithm \ref{Alg-CDA}.
	
	\begin{algorithm}
		\caption{CDA for source point clustering.}
		\label{Alg-CDA}
		\SetKwInOut{Input}{Input}\SetKwInOut{Output}{Output}
		\Input{Source points $x_{1},\ldots,x_{n}$, depots $d_{1},\ldots,d_{m}$, relative cluster sizes $\mu_{1}, \ldots, \mu_{m}$ with $\sum\limits_{j=1}^{m}\mu_{j}=1$\;}
		\Output{Clusters $\mathcal{C}_{1},\ldots,\mathcal{C}_{m}$\;}
		Initialize cluster centers $Q^{\text{clu}}_{1}, \ldots, Q^{\text{clu}}_{m}$\;
		Initialize $\eta_{j}=\mu_{j}, \ j=1,2,\cdots,m$\;
		Initialize the annealing parameter $\beta$\;
		\While{not converge}{
			Compute the association probabilities: $u_{i,j}
			=
			\frac{
				\eta_j\exp\{-\beta\kappa(x_{i},Q_{j}^{\mathrm{clu}},d_{j})\}
			}{
				\sum\limits_{k=1}^{m}
				\eta_k\exp\{-\beta\kappa(x_{i},Q_{k}^{\mathrm{clu}},d_{k})\}
			}, ~ i=1,\ldots,n, ~ j=1,\ldots,m$\;
			\For{$j=1$ \KwTo $m$}{
				Update the auxiliary parameter: $\eta_{j}\leftarrow\frac{\mu_{j}\eta_{j}}{\frac{1}{n}\sum\limits_{i=1}^{n}u_{i,j}}$\;
				Update the cluster probability: $p(Q^{\text{clu}}_{j})\leftarrow\frac{1}{n}\sum\limits_{i=1}^{n}u_{i,j}$\;
				Update the cluster center: $Q^{\text{clu}}_{j}\leftarrow\frac{\sum\limits_{i=1}^{n}u_{i,j}x_{i}}{\sum\limits_{i=1}^{n}u_{i,j}}$\;
			}
			$\beta \leftarrow 1.001\beta$ \;
		}
		\For{$i=1$ \KwTo $n$}{
			Assign source point $x_{i}$ to cluster $\mathcal{C}_j$ with $j=\arg\max\limits_{l\in\left\{1,\ldots,m\right\}}u_{i,l}$\;
		}
	\end{algorithm}
	
	\subsection{Monte Carlo tree search for multi-vibrator routing}
	After the constrained clustering phase, each cluster is assigned to one vibrator. However, the problem remains challenging because routing decisions within individual clusters are still coupled through the activation-time scheduling problem involving all vibrators. To address this issue, we develop a localized routing framework based on MCTS. The proposed framework decomposes the large-scale problem into a sequence of local route construction decisions. At each iteration, each vibrator selects a subset of nearby unserved source points as its candidate set. MCTS is then used to construct local route segments for all vibrators simultaneously. After a set of candidate route segments is generated, a TD-aware scheduling procedure is introduced to determine activation start times and evaluate the resulting completion time. The completion time is then used as the reward in MCTS, thereby guiding the search toward high-quality routing and scheduling decisions.
	
	To formalize the localized route construction process, we model it as a finite-horizon Markov Decision Process (MDP). An MDP is defined by a state space $\mathcal{S}$, an action space $\mathcal{A}$, a state transition probability $P$, a reward function $R$, and a discount factor $\gamma$. At step $t$, the agent observes a state $s_{t}\in\mathcal{S}$, takes an action $a_{t}\in\mathcal{A}$, and transitions to a new state $s_{t+1}\in\mathcal{S}$ according to $P(s_{t+1}|s_{t}, a_{t})$. The reward function $R(s_{t}, a_{t})$ evaluates the quality of taking action $a_{t}$ at state $s_{t}$, and $\gamma\in(0,1]$ is the discount factor that controls the relative importance of future rewards. The objective is to find an optimal policy $\pi^{*}: \mathcal{S} \longrightarrow \mathcal{A}$ that maximizes the expected cumulative discounted reward:
	\begin{equation}
		\begin{aligned}
			\pi^{*}=\arg\max\limits_{\pi}\mathbb{E}\left[\sum\limits_{t=0}^{H}\gamma^{t}R(s_{t},\pi(s_{t}))\right],
		\end{aligned}
	\end{equation}
	where $H$ denotes the planning horizon. For large-scale routing problems, directly deriving the optimal policy is computationally prohibitive due to the rapidly increasing state and action spaces. MCTS provides an efficient sampling-based alternative by selectively exploring promising parts of the search space.
	
	In the proposed framework, we use a decentralized routing framework that employs MCTS to coordinate multiple vibrators under TD rule constraints. MCTS incrementally constructs a search tree $\mathcal{T}$ by sampling trajectories $(s', r, a)$, where each node in $\mathcal{T}$ represents a state that can be reached from the initial state. The state $s_{t}$ represents the partial routes constructed for all vibrators up to step $t$ within the current local planning window. The action $a_{t}$ is a joint action that selects the next source point for each vibrator from its localized candidate set. The reward is defined as the negative makespan derived from the TD-aware scheduling problem. To improve scalability, a rolling-horizon strategy is adopted. Instead of optimizing complete routes over all remaining source points at once, MCTS optimizes only a short $H_{\text{roll}}$-step route segment within a localized candidate set. These local route segments are then appended to the global routes, and the process is repeated until all source points are served. 
	
	\subsubsection{Localized routing via $H_{\text{roll}}$-step lookahead}
	Global optimization of all vibrator routes is computationally prohibitive, particularly when each candidate route must be evaluated together with activation-time scheduling under TD rule constraints. Therefore, we adopt a localized routing paradigm based on $H_{\text{roll}}$-step lookahead. For each vibrator $V_{i}$, starting from the start position $d_{i}$ of the local planning window. In the first localized routing iteration, $d_{i}$ is the depot of vibrator $V_{i}$. For vibrator $V_{i}$, the $K_{\text{nb}}$ nearest unserved source points are selected from its assigned cluster $\mathcal{C}_{i}$, forming a localized candidate set:
	\begin{equation}
		\mathcal{N}_{\text{nb}}^{(i)}=\left\{x_{i,1},\ldots,x_{i,K_{\text{nb}}}\right\}\subset \mathcal{C}_{i}, \ |\mathcal{N}_{\text{nb}}^{(i)}|=K_{\text{nb}}.
	\end{equation}
	Within each candidate set $\mathcal{N}_{\text{nb}}^{(i)}$, MCTS constructs a route segment of length $H_{\text{roll}}$, where $H_{\text{roll}}\leq K_{\text{nb}}$. The routing policy for vibrator $V_{i}$ is represented by an injective mapping $\pi_{i}$, which determines the visiting order of selected candidate source points: 
	\begin{equation}
		\begin{aligned}
			& R_{\text{loc}}^{(i)}=\left(x_{i,\pi_{i}(1)}, \ldots, x_{i,\pi_{i}(H_{\text{roll}})}\right), \\
			\text{s.t.} \ &  \pi_{i}(t)\in\left\{1,\ldots,K_{\text{nb}}\right\}, \ t=1,\ldots,H_{\text{roll}}, \\
			& \pi_{i}(j)\neq \pi_{i}(k), \ \forall j\neq k.
		\end{aligned}
	\end{equation}
	Thus, each candidate source point can be visited at most once within the current planning window. After the $H_{\text{roll}}$-step route segment is determined, it is appended to the global route of the corresponding vibrator, and the start position is updated to the last source point in the segment. This rolling-horizon procedure reduces complete route optimization to repeated local optimization, making the method scalable for large-scale field instances.
	
	\subsubsection{MCTS for coordinated multi-vibrator routing}
	MCTS is a sampling-based heuristic search method that combines tree search with randomized simulation. It incrementally builds a search tree by repeatedly executing four phases: selection, expansion, simulation, and backpropagation. In this paper, these phases are adapted to coordinated multi-vibrator routing with TD-aware scheduling evaluation.
	
	\textbf{Selection.} 
	The selection phase traverses the current search tree from the root node to a leaf node by balancing exploitation and exploration. The root node represents the start positions of all vibrators at the beginning of the local planning window:
	\begin{equation}
		s_{0}=\left\{d_{1},\ldots,d_{m}\right\},
	\end{equation} 
	where $d_{i}$ is the start position of vibrator $V_{i}$. A node at depth $t$ represents the partial joint route constructed during the first $t$ steps: 
	\begin{equation}
		s_{t}=\left(s_{0}, a_{1}, \ldots, a_{t}\right),
	\end{equation}
	where 
	\begin{equation}
		a_{j}=\left(x_{1,\pi_{1}(j)}, x_{2,\pi_{2}(j)}, \ldots, x_{m,\pi_{m}(j)}\right) ~(j=1,\ldots,t)
	\end{equation}
	is the joint action at step $j$, specifying the source points selected for all vibrators. 
	
	At a nonterminal state $s_{t}$, the next action is selected using the upper confidence bound (UCB) strategy \citep{MCTS}:
	\begin{equation}
		\begin{aligned}
			a_{t}=\arg\max\limits_{a \in A(s_{t})} \left\{Q(s_{t},a)+C\sqrt{\frac{\ln N(s_{t})}{N(s_{t},a)}}\right\},
		\end{aligned}
		\label{eq_UCB}
	\end{equation}
	where $A(s_{t})$ denotes the admissible joint action set at state $s_{t}$, $Q(s_{t},a)$ is the empirical mean reward of taking action $a$ at state $s_{t}$, $N(s_{t})$ is the visit count of state $s_{t}$, and $N(s_{t},a)$ is the visit count of the state-action pair $(s_{t},a)$. The parameter $C$ controls the exploration-exploitation tradeoff and is set to $\sqrt{2}$ in this study. For each vibrator, the admissible actions are the unvisited source points in its candidate set within the current planning window. 
	
	\textbf{Expansion.} 
	When the selection phase reaches a node that has not been visited before, there is no information available from previous iterations to assess the quality of the node. The expansion phase adds one or more child nodes to the search tree. Each child node corresponds to an admissible joint action, namely a combination of one candidate source point for each vibrator. To realize the collaborative multi-vibrator routing, we use a decentralized sampling strategy based on spatial proximity. Specifically, the joint sampling probability is approximated as the product of individual vibrator transition probabilities:
	\begin{equation}
		\begin{aligned}
			P\left(a_{t}|s_{0}, s_{1},\ldots,s_{t-1}\right)
			=\prod\limits_{i=1}^{m}P\left(x_{i,\pi_{i}(t)}|d_{i},x_{i,\pi_{i}(1)},\ldots,x_{i,\pi_{i}(t-1)}\right).
		\end{aligned}
		\label{eq_independency}
	\end{equation}
	For each vibrator $V_{i}$, the transition probability is computed using a distance-based softmax function \citep{SoftDist}:
	\begin{equation}
		\begin{aligned}
			P\left(x_{i,\pi_{i}(t)}|d_{i},x_{i,\pi_{i}(1)},\ldots,x_{i,\pi_{i}(t-1)}\right)
			=\frac{\exp\left\{\|x_{i,\pi_{i}(t)}-x_{i,\pi_{i}(t-1)}\|_{2}/\tau\right\}}{\sum\limits_{c\in \mathcal{N}_{\text{nb}}^{(i)}\setminus \left\{x_{i,\pi_{i}(1)},\ldots,x_{i,\pi_{i}(t-1)}\right\}}\exp\left\{-\|c-x_{i,\pi_{i}(t-1)}\|_{2}/\tau\right\}},
		\end{aligned}
		\label{eq_prob}
	\end{equation}
	where $\tau$ is a smoothing parameter.
	
	\textbf{Simulation.} The simulation phase evaluates the potential quality of the newly expanded node. Starting from the node, the algorithm performs a rollout until the $H_{\text{roll}}$-step route segment is completed. For a classical VRP, a natural evaluation metric is the total travel distance: 
	\begin{equation}
		\begin{aligned}
			f\left(R_{\text{loc}}^{(1)},\ldots,R_{\text{loc}}^{(m)}\right)=\sum\limits_{i=1}^{m}\sum\limits_{t=1}^{H_{\text{roll}}-1}\left\|x_{i,\pi_{i}(t+1)}-x_{i,\pi_{i}(t)}\right\|_{2}.
		\end{aligned}
	\end{equation}
	However, travel distance cannot capture the temporal conflicts in multi-vibrator vibroseis acquisition. Therefore, in this study, each rollout solution is evaluated by a TD-aware scheduling subproblem, which determines activation start times for the generated route segments and computes the corresponding maximum completion time. As detailed in Section \ref{Time_scheduling}, the overall objective is to minimize the makespan obtained from the TD-aware scheduling evaluation.
	
	\textbf{Backpropagation.} After a rollout is completed, the obtained reward is propagated backward along the explored path in the search tree. For each state-action pair $(s_{t}, a_{t})$ on the path, the statistics are updated as follows:
	\begin{equation}
		\begin{aligned}
			N_{l+1}(s_{t},a_{t})&=N_{l}(s_{t},a_{t})+1,\\
			Q_{l+1}(s_{t},a_{t})&=\frac{N_{l}\times Q_{l}(s_{t},a_{t})+r_{l}}{N_{l+1}},
		\end{aligned}
	\end{equation}
	where $N_{l}(s_{t}, a_{t})$ and $Q_{l}(s_{t}, a_{t})$ denote the cumulative visit count and empirical mean reward of the state-action pair $(s_{t}, a_{t})$ after $l$ iterations, respectively, and $r_{l}$ represents the TD-aware reward obtained from the scheduling problem. The initialization $N_{0}(s_{t},a_{t})=0$ and $Q_{0}(s_{t},a_{t})=0$ ensures unbiased estimation.
	
	The complete workflow of the proposed MCTS-based localized routing framework is summarized in Algorithm \ref{Alg-MCTS}.
	
	\begin{algorithm}
		\caption{MCTS for localized route generation.}
		\label{Alg-MCTS}
		\SetKwInOut{Input}{Input}\SetKwInOut{Output}{Output}
		\Input{Candidate sets $\mathcal{N}_{\text{nb}}^{(1)},\ldots, \mathcal{N}_{\text{nb}}^{(m)}$, start positions $d_1,\ldots,d_m$, planning horizon $H_{\mathrm{roll}}$\;}
		\Output{Localized route segments $R_{\text{loc}}^{(1)},\ldots,R_{\text{loc}}^{(m)}$\;}
		Initialize the MCTS search tree $\mathcal{T}$ with root state $s_{0}=\left\{d_{1},\ldots,d_{m}\right\}$\;
		\While{within computational budget}{
			\textbf{Selection:} select a node $s_{t}$ according to the UCB mechanism in \eqref{eq_UCB}\;
			\textbf{Expansion:} expand $s_{t}$ by generating a child node $s_{t+1}$ corresponding to admissible actions\;
			\textbf{Simulation:} perform a rollout from the newly expanded node until an $H_{\mathrm{roll}}$-step route segment is completed, and evaluate the resulting route segment using the TD-aware scheduling problem\;
			\textbf{Backpropagation:} propagate the simulation results backward along the explored path and update node statistics\;
		}
		Extract the best localized route segments $R_{\text{loc}}^{(1)},\ldots,R_{\text{loc}}^{(m)}$ from the search tree\;
	\end{algorithm}
	
	\subsection{Time scheduling within MCTS}\label{Time_scheduling}
	To evaluate candidate routes generated by MCTS, a scheduling strategy is required to determine activation start times and ensure temporal feasibility under the TD rule. Given a set of candidate routes, the scheduling subproblem optimizes the waiting times inserted along the routes to minimize the overall completion time while satisfying all TD rule constraints.
	
	Given the candidate routes of $m$ vibrators, the route of vibrator $V_{i}$ and its corresponding time sequence are defined as
	\begin{equation}
		\begin{aligned}
			R^{(i)}&=\left(x_{0}^{(i)}, x_{1}^{(i)}, \ldots, x_{n_{i}}^{(i)}\right), \\
			A^{(i)}&=\left(a_{0}^{(i)}, a_{1}^{(i)}, \ldots, a_{n_{i}}^{(i)}\right),
		\end{aligned}
	\end{equation}
	where $x_{0}^{(i)}$ denotes the start position of vibrator $V_{i}$, $x_{j}^{(i)}$ denotes the $j$-th source point visited by vibrator $V_{i}$, and $a_{j}^{(i)}$ denotes the activation start time at $x_{j}^{(i)}$ for $j=1,\ldots,n_i$. The value $a_{0}^{(i)}$ denotes the departure time from the start position, which is not an activation point. The spatial distance and travel time between two nodes $x^{(i)}_{j}$ and $x^{(p)}_{q}$ are defined as 
	\begin{equation}
		\begin{aligned}
			\varphi^{(i,p)}_{j,q}&=\left\|x^{(i)}_{j}-x^{(p)}_{q}\right\|_{2}, \\
			t^{(i,p)}_{j,q}&=\frac{\varphi^{(i,p)}_{j,q}}{v}.
		\end{aligned}
	\end{equation}
	For consecutive nodes along the route of the same vibrator, i.e., $i = p$ and $q = j + 1$, $t^{(i, i)}_{j,j+1}$ represents the intra-route travel time. For source points served by different vibrators, i.e., $i \neq p$, the TD rule determines the minimum required activation-time interval $t^{(i,p)}_{j,q}$ according to the spatial distance  $\varphi^{(i,p)}_{j,q}$. 
	
	Let $w_{j}^{(i)}\geq 0$ denote the waiting time inserted before activating source point $x_{j}^{(i)}$. For vibrator $V_{i}$, the activation start time at the $j$-th source point $x^{(i)}_{j}$ can be recursively expressed as 
	\begin{equation}
		\begin{aligned}
			& a^{(i)}_{1}=a^{(i)}_{0}+t^{(i,i)}_{0,1}+w^{(i)}_{1},
			\\
			& a^{(i)}_{j}=a^{(i)}_{j-1}+T_{a}+t^{(i,i)}_{j-1,j}+w^{(i)}_{j}=a^{(i)}_{0}+\sum\limits_{k=1}^{j} \left(T_{a}+t^{(i,i)}_{k-1,k}+w^{(i)}_{k}\right), \ j=2,\ldots,n_{i}.
		\end{aligned}
	\end{equation}
	This expression incorporates travel time, activation duration, and inserted waiting time along the route. 
	
	Given the candidate routes, the scheduling subproblem can be formulated as
	\begin{equation}
		\begin{aligned}
			& \min\limits_{w^{(i)}_{j},i\in\left\{1,2,\ldots,m\right\},j\in\left\{1,2,\ldots,n_{i}\right\}}\max\limits_{i} \left(a^{(i)}_{n_{i}}+T_{a}\right),\\
			\text{s.t.} \ &  \left|a^{(i)}_{j}-a^{(p)}_{q}\right|\geq t^{(i,p)}_{j,q},  \\
			& \ w^{(i)}_{j}\geq 0, \\
			& \forall i, p \in\left\{1,\ldots,m\right\}, \ \forall j\in\left\{1,\ldots,n_{i}\right\}, \ \forall q\in\left\{1,\ldots,n_{p}\right\}.
		\end{aligned}
		\label{eq-ques-single}
	\end{equation}
	The objective minimizes the makespan, namely the maximum completion time among all vibrators. The TD rule constraints require the activation start times of spatially close source points served by different vibrators to be sufficiently separated. The total number of constraints is $\mathcal{O}\left(\sum\limits_{1\leq i,p\leq m,i\neq p} n_{i}n_{p}+n\right)$. For uniformly distributed source points, i.e., $n_{i}=\frac{n}{m}$, this becomes $\mathcal{O}\left(\frac{(m-1)n^{2}}{2m}+n\right)=\mathcal{O}\left(n^2\right)$, indicating that the number of constraints grows quadratically with the total number of source points. 
	
	Let $N_{\text{max}}=\max\left\{n_{1}, n_{2}, \ldots, n_{m}\right\}$ denote the maximum route length among all vibrators. To obtain a compact matrix representation, all route-dependent vectors are zero-padded to length $N_{\text{max}}$. Define the following matrices: 
	\begin{equation}
		\begin{aligned}
			&\mathbf{\Gamma}=
			\begin{bmatrix}
				1 & 0 & \cdots & 0 \\	
				1 & 1 & \cdots & 0 \\
				\vdots & \vdots & \ddots & \vdots \\	
				1 & 1 & \cdots & 1
			\end{bmatrix}, ~
			\mathbf{\Theta}^{(i,p)}=
			\begin{bmatrix}
				t^{(i,p)}_{1,1} & t^{(i,p)}_{1,2} & \cdots & t^{(i,p)}_{1,N_{\text{max}}} \\	
				t^{(i,p)}_{2,1} & t^{(i,p)}_{2,2} & \cdots & t^{(i,p)}_{2,N_{\text{max}}} \\
				\vdots & \vdots & \ddots & \vdots \\	
				t^{(i,p)}_{N_{\text{max}},1} & t^{(i,p)}_{N_{\text{max}},2} & \cdots & t^{(i,p)}_{N_{\text{max}},N_{\text{max}}}
			\end{bmatrix}, ~
			\mathbf{C}=
			\begin{bmatrix}
				\mathbf{c}^{(1)T}\\
				\mathbf{c}^{(2)T}\\
				\vdots\\
				\mathbf{c}^{(m)T}
			\end{bmatrix}^{T}, \\
			&\mathbf{D}=
			\begin{bmatrix}
				\mathbf{d}^{(1)T}\\
				\mathbf{d}^{(2)T}\\
				\vdots\\
				\mathbf{d}^{(m)T}\\
			\end{bmatrix}^{T}, ~
			\mathbf{E}=
			\begin{bmatrix}
				\mathbf{e}^{(1)T}\\
				\mathbf{e}^{(2)T}\\
				\vdots\\
				\mathbf{e}^{(m)T}\\
			\end{bmatrix}^{T}
			\triangleq
			\begin{bmatrix}
				\mathbf{c}^{(1)T}+\mathbf{d}^{(1)T}\\
				\mathbf{c}^{(2)T}+\mathbf{d}^{(2)T}\\
				\vdots\\
				\mathbf{c}^{(m)T}+\mathbf{d}^{(m)T}\\
			\end{bmatrix}^{T},
		\end{aligned}
	\end{equation}
	where $\mathbf{\Gamma}\in\mathbb{R}^{N_{\text{max}}\times N_{\text{max}}}$ denotes an accumulation operator for computing cumulative operational time, and $\mathbf{\Theta}^{(i,p)}\in\mathbb{R}^{N_{\text{max}}\times N_{\text{max}}}$ represents the temporal constraint matrix encoding the TD rule requirements between vibrators $i$ and $p$. The vectors $\mathbf{c}^{(i)}, \mathbf{d}^{(i)}\in \mathbb{R}^{N_{\text{max}}}$ correspond to the service times and travel times for vibrator $i$, respectively. These quantities are formally defined as follows:
	\begin{equation}
		\begin{aligned}
			&\mathbf{c}^{(i)}=[\underbrace{T_{a},T_{a},\ldots,T_{a}}_{n_{i}},0,\ldots,0]^{T},\\
			&\mathbf{d}^{(i)}=\left[t^{(i,i)}_{0,1},t^{(i,i)}_{1,2},\ldots,t^{(i,i)}_{n_{i}-1,n_{i}},0,\ldots,0\right]^{T}.
		\end{aligned}
	\end{equation}
	Specifically, for the temporal separation matrix $\mathbf{\Theta}^{(i,p)}$, the entries are defined as 
	\begin{equation}
		\begin{aligned}
			t_{j,q}^{(i,p)}=0, ~\text{if} ~j>n_{i} ~\text{or} ~q>n_{p}.
		\end{aligned}
	\end{equation}
	The zero-padded structure ensures dimensional consistency across heterogeneous vehicle sequences.
	
	We introduce the variable matrix $\mathbf{W}=[\mathbf{w}^{(1)},\ldots,\mathbf{w}^{(m)}]$ $\in \mathbb{R}^{N_{\text{max}}\times m}$, where each column vector 
	\begin{equation}
		\mathbf{w}^{(i)}=
		[w_1^{(i)},w_2^{(i)},\ldots,w_{n_i}^{(i)},0,\ldots,0]^T
	\end{equation}
	represents the waiting time variables associated with vibrator $i$. This formulation provides a compact and unified representation of the original coordination problem in (\ref{eq-ques-single}), expressed as
	\begin{equation}
		\begin{aligned}
			&\min\limits_{\mathbf{w}} \max\limits_{i} \ \mathbf{1}_{N_{\text{max}}}^{T}\left(\mathbf{e}^{(i)}+\mathbf{w}^{(i)}\right),\\
			\text{s.t.} &\left|\mathbf{\Gamma}\left(\mathbf{e}^{(i)}+\mathbf{w}^{(i)}\right)-\mathbf{\Omega}_{j}\mathbf{\Gamma}\left(\mathbf{e}^{(p)}+\mathbf{w}^{(p)}\right)\right| \succeq \text{diag}\left(\mathbf{\Theta}^{(i,p)}\mathbf{\Omega}_{j}^{T}\right), \\
			& \mathbf{x}^{(i)}\succeq 0,\\
			& \forall V_i,V_p \in\left\{1,2,\ldots,m\right\},\forall j \in\left\{1,2,\ldots,N_{\text{max}}\right\},
		\end{aligned}
		\label{eq_que_array_ori}
	\end{equation}
	where $\mathbf{1}_{N_{\text{max}}}\in\mathbb{R}^{N_{\text{max}}}$ denotes an all-ones vector, and $\mathbf{\Omega}_{j}\in\mathbb{R}^{N_{\text{max}}\times N_{\text{max}}} (j\in \left\{1,2,\ldots,N_{\text{max}}\right\})$ represents a cyclic permutation matrix defined as $\mathbf{\Omega}_{j}=\left[\bm{\omega}_{j},\ldots,\bm{\omega}_{N_{\text{max}}},\bm{\omega}_{1},\ldots,\bm{\omega}_{j-1}\right]^{T}$, where $\bm{\omega}_{j}\in \mathbb{R}^{N_{\text{max}}}$ is the standard basis vector satisfying $\omega_{j,k}=\mathbf{I}\left\{j=k\right\} (k\in \left\{1,2,\ldots,N_{\text{max}}\right\})$. The cyclic permutation matrices allow all pairwise TD-rule constraints between two activation start time vectors to be expressed compactly. For a vector $\mathbf{h}\in\mathbb{R}^{N_{\text{max}}}$, $|\mathbf{h}|$ denotes the elementwise absolute value of $\mathbf{h}$, i.e.,
	$
	|\mathbf{h}|=\left[|h_1|,|h_2|,\ldots,|h_{N_{\max}}|\right]^T.
	$
	For a matrix $\mathbf{\Sigma}$, $\operatorname{diag}(\mathbf{\Sigma})$ denotes the column vector formed by the diagonal elements of $\mathbf{\Sigma}$. For vectors $\mathbf{h},\mathbf{g}\in\mathbb{R}^{N_{\text{max}}}$, $\mathbf{h}\succeq \mathbf{g}$ means $h_i\geq g_i$.
	
	Compared with the scalar formulation in \eqref{eq-ques-single}, the vectorized formulation operates on $mN_{\text{max}}$ waiting time variables and contains $\mathcal{O}\left(\frac{m(m-1)N_{\text{max}}^2}{2}+mN_{\text{max}}\right)$ constraints. Under uniformly distributed source points, this complexity remains $\mathcal{O}(n^2)$. Although the intrinsic constraint complexity is unchanged, the vectorized formulation provides a more structured representation and improves computational efficiency in the scheduling evaluation module.
	
	The purpose of this scheduling optimization is twofold. First, it determines feasible activation start times for the candidate routes generated by MCTS. Second, it provides the resulting makespan as the route evaluation cost, which is then converted into the reward for MCTS. 
	
	The scheduling subproblem is implemented in Gurobi with two variants. The baseline formulation in \eqref{eq-ques-single} is denoted as TD-MILP, whereas the compact vectorized formulation in \eqref{eq_que_array_ori} is denoted as TD-MILP-C. 
	
	\section{Experiments}
	We evaluate the effectiveness of the proposed approach on the multi-vibrator routing and activation-time scheduling problem in vibroseis acquisition. First, we compare DasMCTS with several baseline routing methods and expert-designed routes on field datasets. Second, we conduct ablation studies to assess the contribution of the key components in DasMCTS and to examine the robustness of the proposed method under different hyperparameter configurations.
	
	\subsection{Experimental setup}
	We consider three types of synthetic datasets with different source point layouts and TD rule settings. All experiments adopt the slope TD rule. The vibrator travel speed is set to $v=10$ m/s, and the activation duration at each source point is fixed as $T_{a}=10$ s. The first type of synthetic dataset uses grid-based source point layouts, where source points are arranged at intervals of 50 m $\times$ 150 m. A relatively relaxed TD rule setting is adopted, with $D_{0}=149$ m, $D_{1}=151$ m, and $\delta_{0}=5$ s. 
	The second type also uses grid-based layouts, but the source points are arranged at intervals of 25 m $\times$ 150 m under a more stringent TD rule setting, with $D_{0}=25$ m, $D_{1}=500$ m, and $\delta_{0}=5$ s. The third type consists of randomly distributed source points within a 500 m $\times$ 500 m area, with TD rule parameters $D_{0}=0$ m, $D_{1}=300$ m, and $\delta_{0}=5$ s. For the synthetic datasets, the notation S$A\_B\_C$ is used to denote the $A$-th synthetic dataset with $B$ vibrators and $C$ source points.
	
We validate the proposed method on six field datasets provided by BGP Inc. These datasets contain 15 to 17 vibrators and 18715 to 20307 source points, as summarized in Table \ref{tab_dataset}. For each field dataset, expert-designed routes and their corresponding completion times are available, providing practical reference solutions for evaluating the proposed method. Unless otherwise specified, the default parameters of DasMCTS are set as follows: the view size $K_{\text{nb}}$ is 5, the planning horizon $H_{\text{roll}}$ is 1, and the smoothing parameter is $\tau=0.005$. For the TD rule, the slope formulation is adopted with $D_{0}=500$ m, $D_{1}=750$ m, and $\delta_{0}=7$ s.
\begin{table}
\centering
\caption{Descriptions of the field datasets.}
\label{tab_dataset}
\begin{tabular}{@{}ccc@{}}
\toprule
Dataset & Number of vibrators & Number of source points \\
\midrule
D1 & 17 & 18715 \\
D2 & 15 & 19318 \\
D3 & 17 & 20307 \\
D4 & 17 & 19067 \\
D5 & 16 & 19032 \\
D6 & 16 & 18920 \\
\bottomrule
\end{tabular}
\end{table}

The performance is evaluated using three metrics: the average route length of all vibrators, denoted by $L$ and reported in kilometers; the maximum completion time among all vibrators, denoted by $\mathrm{T}_\mathrm{C}$ and reported in hours; and the CPU time, denoted by $\mathrm{T}_\mathrm{CPU}$ and reported in hours. Given the route $R^{(i)}=(x_0^{(i)},x_1^{(i)},\ldots,x_{n_i}^{(i)})$ of vibrator $V_i$, the corresponding completion time is estimated using the proposed TD-MILP-C formulation in \eqref{eq_que_array_ori}. The two solution quality metrics are defined as
\begin{equation}
\begin{aligned}
\text{L} &=\frac{\sum\limits_{i=1}^{m}\sum\limits_{j=0}^{n_{i}-1}\left\|x_{j+1}^{(i)}-x_{j}^{(i)}\right\|_{2}}{m},\\
\mathrm{T}_\mathrm{C} &=\max\limits_{i=1,\ldots,m}\left\{a_{n_{i}}^{(i)}+T_{a}\right\}.
\end{aligned}
\end{equation}
For all metrics, smaller values indicate better performance.

To evaluate the performance of the proposed method, we compare DasMCTS with several baseline routing approaches. First, we consider the Nearest Insertion and Farthest Insertion methods. Additionally, three metaheuristic algorithms are tested, including GA, PSO, and ACO. For these baseline methods, the same clustering procedure is first used for task allocation, and the nearest neighbor method is adopted for initialization. The baseline methods optimize routes without intermediate TD-aware scheduling feedback, and the proposed scheduling method is then applied after route optimization to compute $\mathrm{T}_\mathrm{C}$. In contrast, DasMCTS integrates routing and scheduling more tightly by repeatedly evaluating candidate route segments through the TD-aware scheduling procedure during the MCTS search. 
To reduce the computational cost of the baseline methods, route length is used as the routing objective during their search process, and $\mathrm{T}_\mathrm{C}$ is evaluated only once after the final routes are obtained. Therefore, for the baseline methods, the reported $\mathrm{T}_\mathrm{CPU}$ values include only the route optimization time and do not include the additional time required for the final $\mathrm{T}_\mathrm{C}$ estimation. For DasMCTS, $\mathrm{T}_\mathrm{CPU}$ includes the repeated TD-aware scheduling evaluations performed during the routing process.

\subsection{Comparative results}
\begin{table*}
\centering
\caption{Comparative experimental results of DasMCTS and baseline algorithms on six field datasets.}
\label{tab_results}
\begin{tabular}{@{}ccccccccc@{}}
\toprule
Dataset & Metric & Nearest Insertion & Farthest Insertion & GA & PSO & ACO & Expert & DasMCTS \\
\midrule
\multirow{3}{*}{D1} 
& L & 37.02 & 36.65 & 33.51 & 34.06 & 32.62 & 33.47 & 34.10 \\
& $\mathrm{T}_\mathrm{C}$ & 8.19 & 8.22 & 8.06 & 8.07 & 8.04 & 10.90 & 8.07 \\
& $\mathrm{T}_\mathrm{CPU}$ & 0.05 & 0.05 & 1.72 & 2.82 & 5.89 & - & 0.73 \\
\midrule
\multirow{3}{*}{D2} 
& L & 41.84 & 40.12 & 36.72 & 36.97 & 36.01 & 37.20 & 37.13 \\
& $\mathrm{T}_\mathrm{C}$ & 9.57 & 9.56 & 9.40 & 9.41 & 9.37 & 12.14 & 9.40 \\
& $\mathrm{T}_\mathrm{CPU}$ & 0.05 & 0.05 & 2.31 & 3.43 & 7.40 & - & 0.71 \\
\midrule
\multirow{3}{*}{D3} 
& L & 39.18 & 38.44 & 35.24 & 35.40 & 33.86 & 36.05 & 35.30 \\
& $\mathrm{T}_\mathrm{C}$ & 8.57 & 8.48 & 8.35 & 8.37 & 8.31 & 13.18 & 8.38 \\
& $\mathrm{T}_\mathrm{CPU}$ & 0.06 & 0.06 & 1.10 & 3.34 & 7.21 & - & 0.81 \\
\midrule
\multirow{3}{*}{D4} 
& L & 36.92 & 35.51 & 32.65 & 33.05 & 31.64 & 34.68 & 32.94 \\
& $\mathrm{T}_\mathrm{C}$ & 8.86 & 8.84 & 8.75 & 8.72 & 8.66 & 11.25 & 8.73 \\
& $\mathrm{T}_\mathrm{CPU}$ & 0.05 & 0.05 & 1.59 & 2.90 & 6.33 & - & 0.74 \\
\midrule
\multirow{3}{*}{D5} 
& L & 39.06 & 38.03 & 34.26 & 34.59 & 33.14 & 36.09 & 34.70 \\
& $\mathrm{T}_\mathrm{C}$ & 8.49 & 8.38 & 8.31 & 8.32 & 8.28 & 11.98 & 8.30 \\
& $\mathrm{T}_\mathrm{CPU}$ & 0.05 & 0.05 & 1.81 & 3.00 & 6.41 & - & 0.71 \\
\midrule
\multirow{3}{*}{D6} 
& L & 38.79 & 38.09 & 34.25 & 34.51 & 33.39 & 36.64 & 34.41 \\
& $\mathrm{T}_\mathrm{C}$ & 10.67 & 10.58 & 10.44 & 10.45 & 10.40 & 12.31 & 10.44 \\
& $\mathrm{T}_\mathrm{CPU}$ & 0.05 & 0.05 & 1.34 & 3.52 & 7.38 & - & 0.75 \\
\bottomrule
\end{tabular}
\end{table*}

\subsubsection{Comparison with baseline methods}
Table \ref{tab_results} reports the comparative results of DasMCTS and the baseline algorithms on the six field datasets. Compared with the two insertion heuristics, DasMCTS consistently achieves lower values of both L and $\mathrm{T}_\mathrm{C}$ on all datasets, although at the expense of higher computational time. This difference is mainly due to the fact that the insertion heuristics optimize routes based primarily on geometric information and do not explicitly incorporate TD-aware schedule evaluation during route construction. As a result, they require very low routing time, whereas DasMCTS repeatedly invokes the scheduling module during the search process.

Among the metaheuristic baselines, ACO obtains the best objective values in most cases, but it requires substantially longer computation times. For example, on D2, ACO takes 7.40 h, whereas DasMCTS takes only 0.71 h. Across all datasets, DasMCTS achieves completion times close to those of GA, PSO, and ACO, while maintaining a much lower computational cost than ACO. This indicates that the proposed localized search scheme provides a favorable trade-off between solution quality and computational efficiency.

It is worth noting that the baseline methods optimize route length during the routing phase and evaluate $\mathrm{T}_\mathrm{C}$ only after the final routes are obtained. In contrast, DasMCTS repeatedly invokes the TD-aware scheduling module during route construction. Therefore, its reported CPU time includes additional scheduling evaluations. Even under this more demanding evaluation setting, DasMCTS remains computationally efficient.

Overall, DasMCTS does not aim to dominate all global metaheuristics. Instead, it provides a scalable routing and scheduling framework that can generate high-quality solutions within short computational times. Its rolling-horizon structure also makes it more suitable for dynamic field operations, where local route adjustment may be required due to changes in source point availability or vibrator status.

\subsubsection{Comparison with expert-designed routes}
The expert-designed routes provide practical reference solutions based on field experience. For a consistent comparison, their completion times are reevaluated using the proposed TD-MILP-C scheduling method. As shown in Table \ref{tab_results}, DasMCTS substantially reduces the maximum completion time on all six datasets. The reduction ranges from 15.19\% on D6 to 36.42\% on D3. In terms of average route length, DasMCTS outperforms the expert-designed routes on five of the six datasets, with the only exception being D1, where its route length is slightly higher.

These results suggest that the proposed method improves operational efficiency mainly through better task allocation, route construction, and TD-aware scheduling. For instance, on D4, DasMCTS reduces L from 34.68 km to 32.94 km and $\mathrm{T}_{\mathrm{C}}$ from 11.25 h to 8.73 h. This corresponds to a 1.74 km reduction in average route length and a 2.52 h reduction in completion time.

\begin{figure}
\centering
\subfigure[Expert global routes]{
\includegraphics[width=0.25\linewidth]{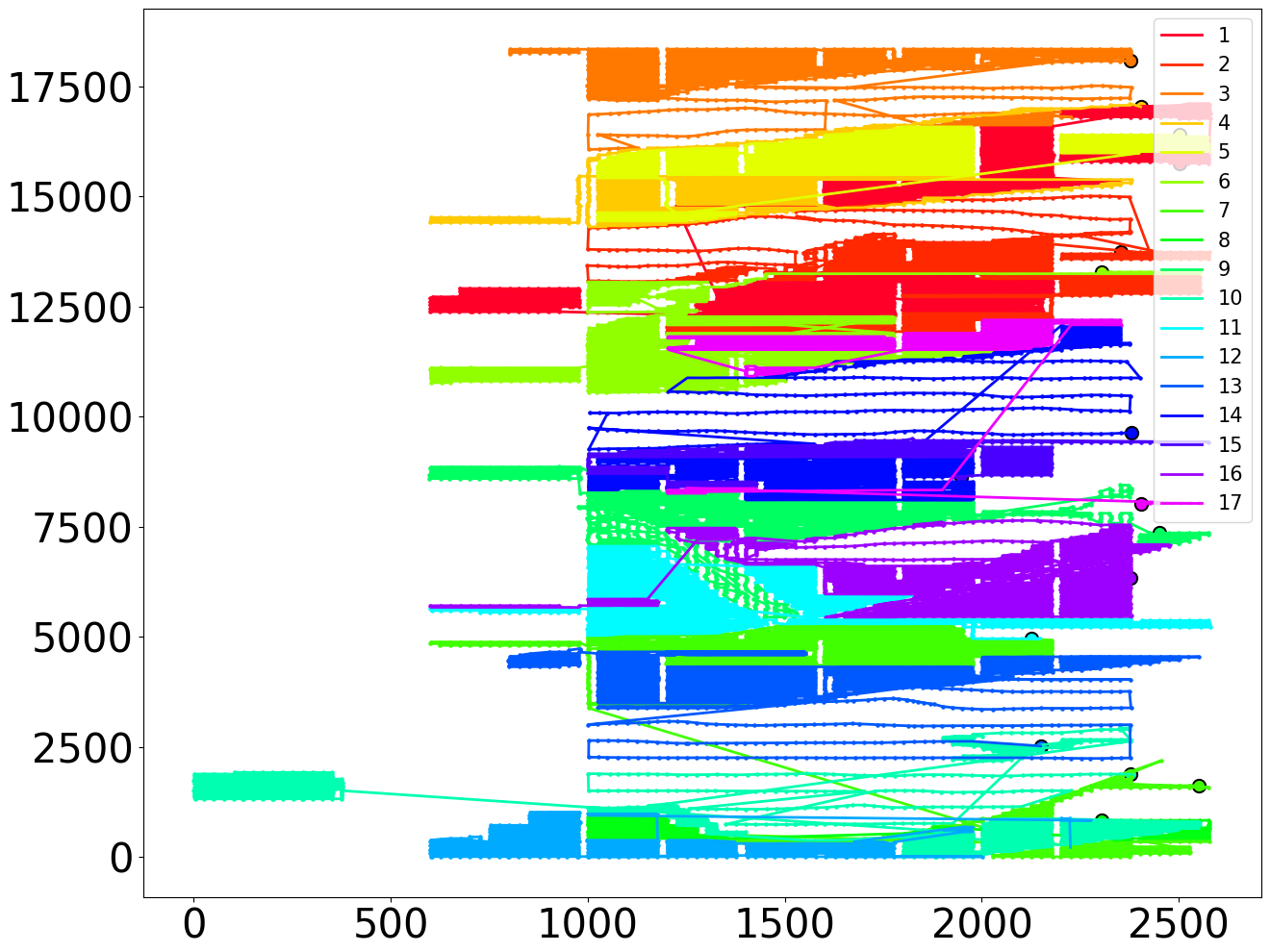}
\label{fig_route_D1_a}
}
\subfigure[Expert local routes]{
\includegraphics[width=0.25\linewidth]{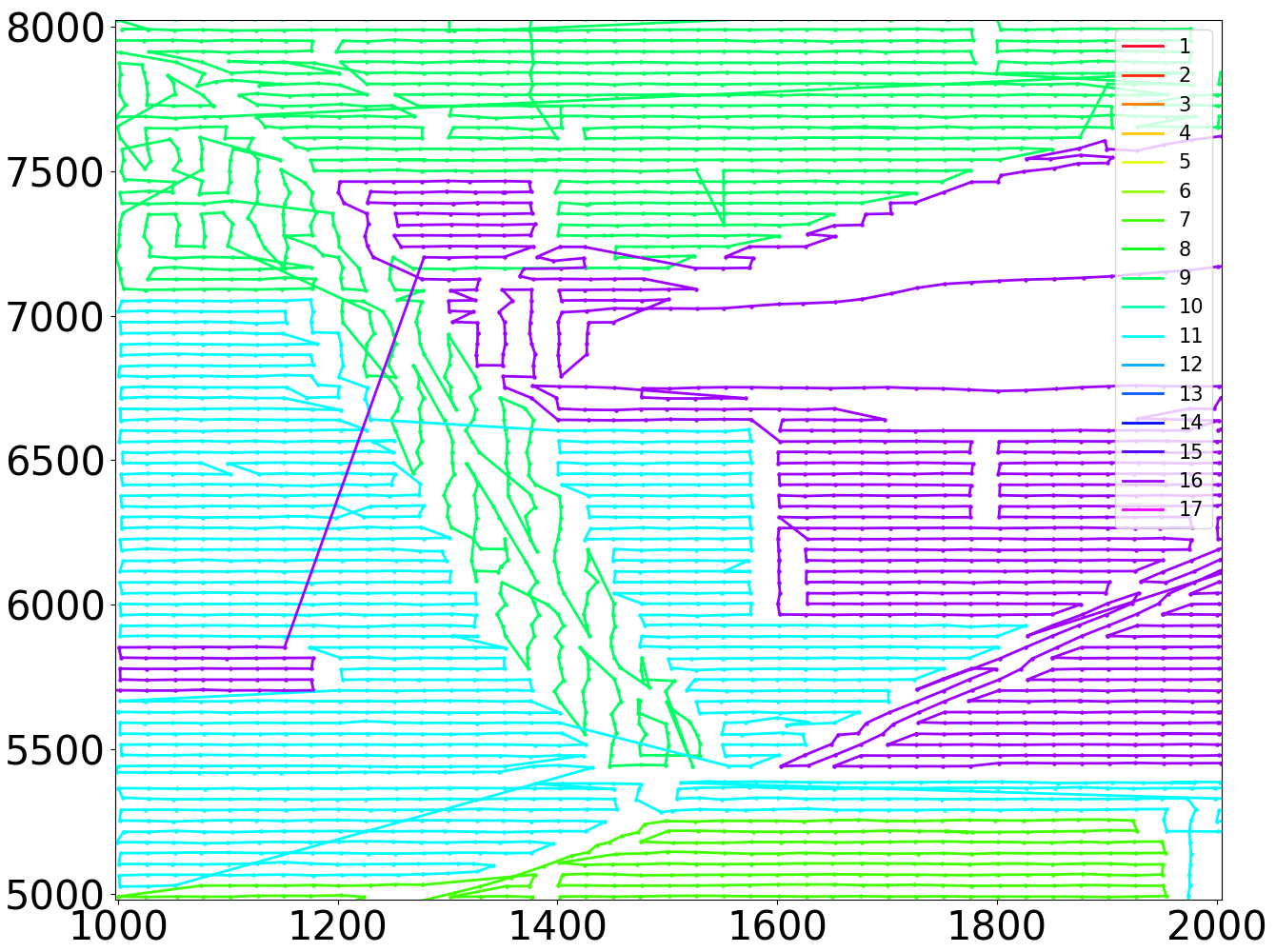}
\label{fig_route_D1_b}
}
\subfigure[Expert local routes]{
\includegraphics[width=0.25\linewidth]{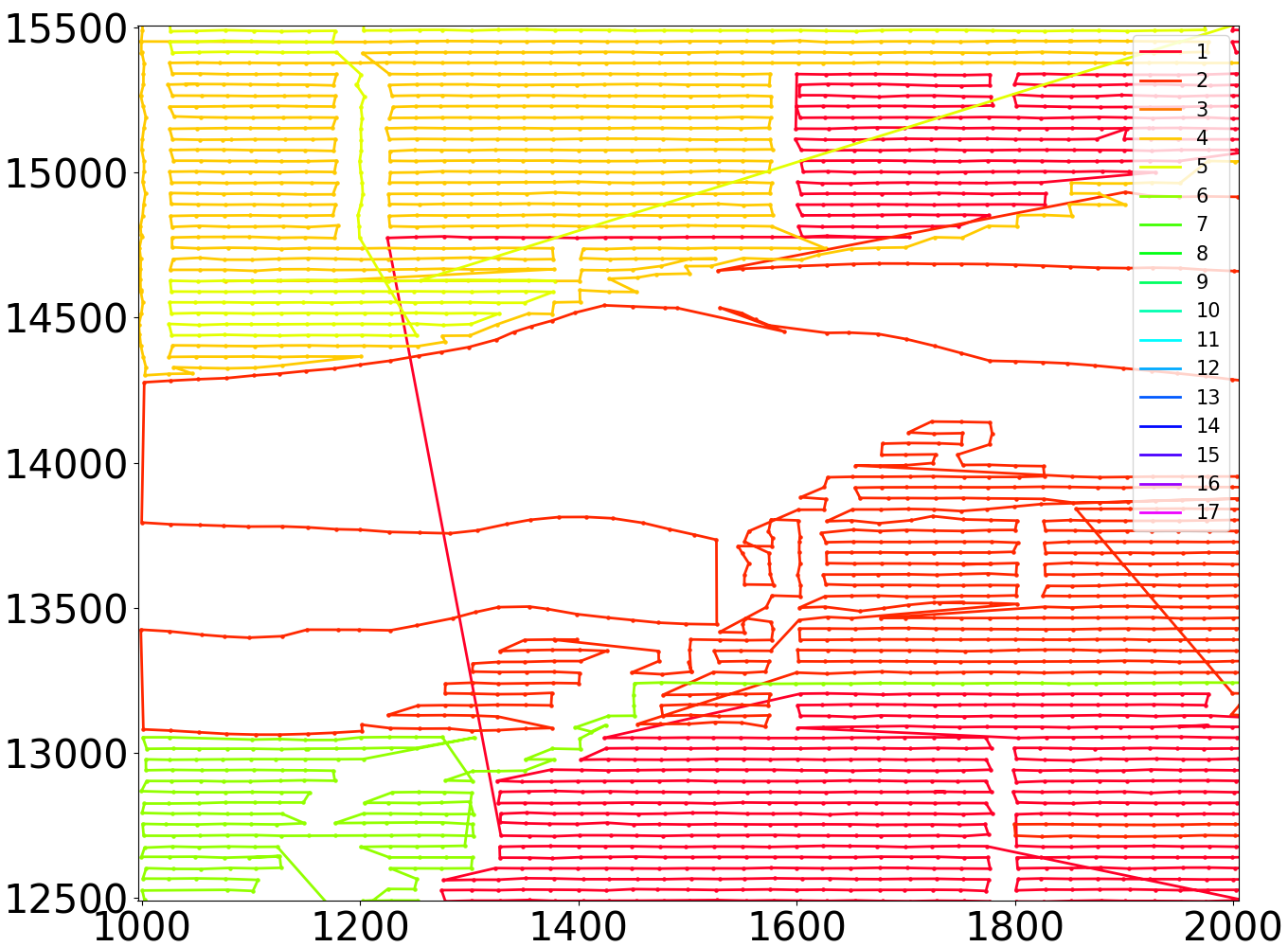}
\label{fig_route_D1_c}
}

\subfigure[DasMCTS global routes]{
\includegraphics[width=0.25\linewidth]{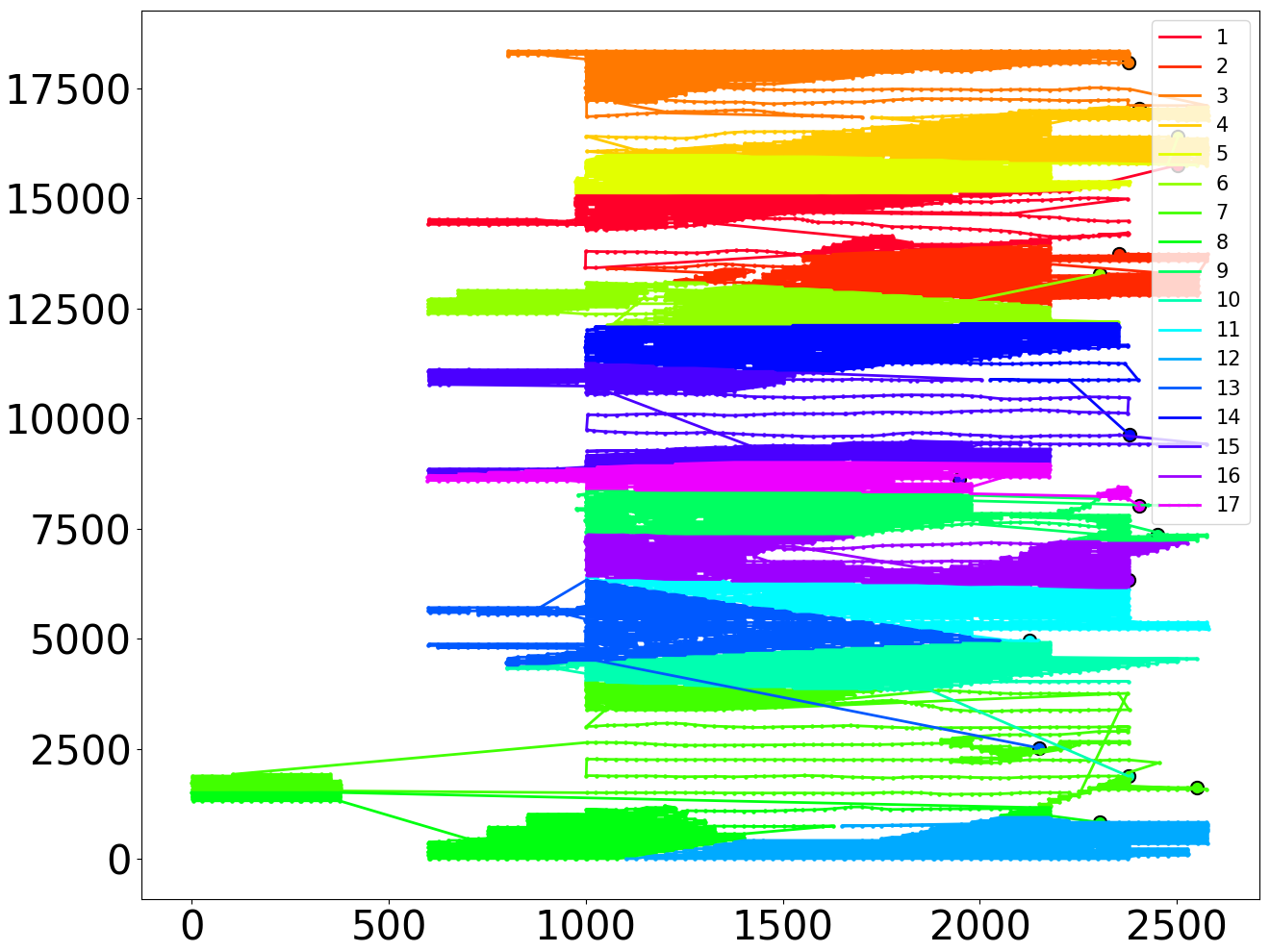}
\label{fig_route_D1_d}
}
\subfigure[DasMCTS local routes]{
\includegraphics[width=0.25\linewidth]{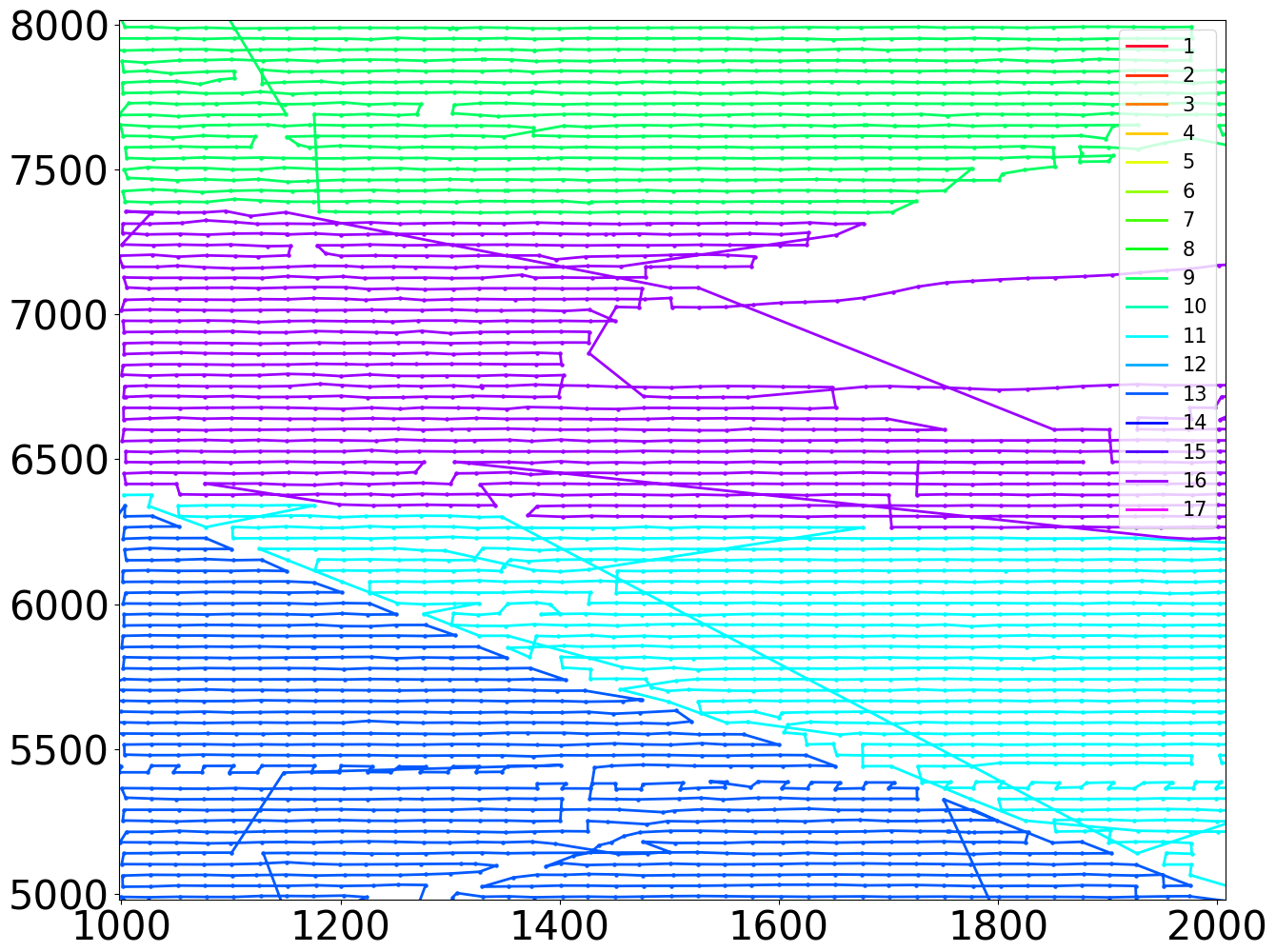}
\label{fig_route_D1_e}
}
\subfigure[DasMCTS local routes]{
\includegraphics[width=0.25\linewidth]{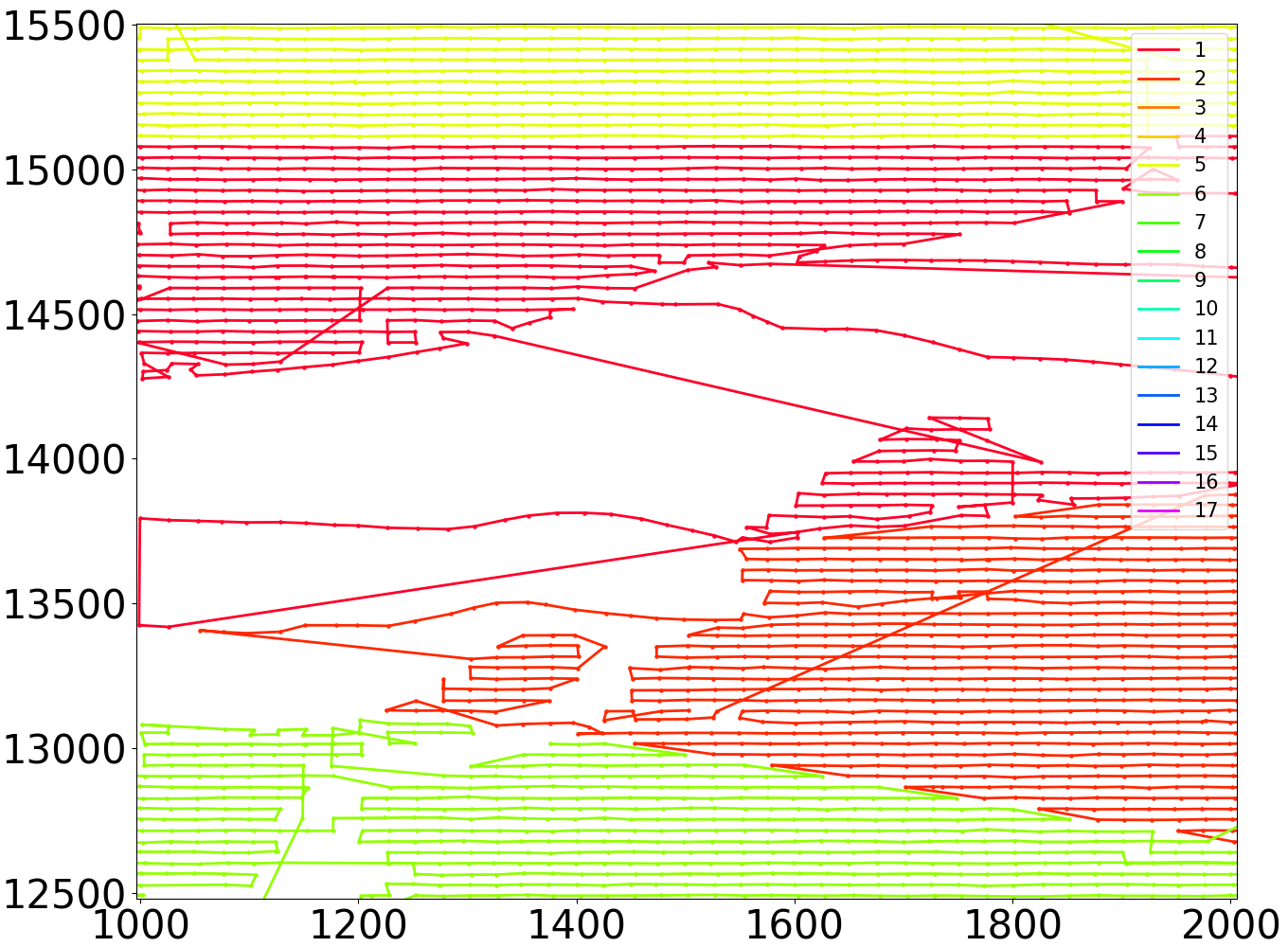}
\label{fig_route_D1_f}
}
\caption{Planned routes on D4.}
\label{fig_route_D1}
\end{figure}

\begin{figure}
\centering
\subfigure[Expert global routes]{
\includegraphics[width=0.25\linewidth]{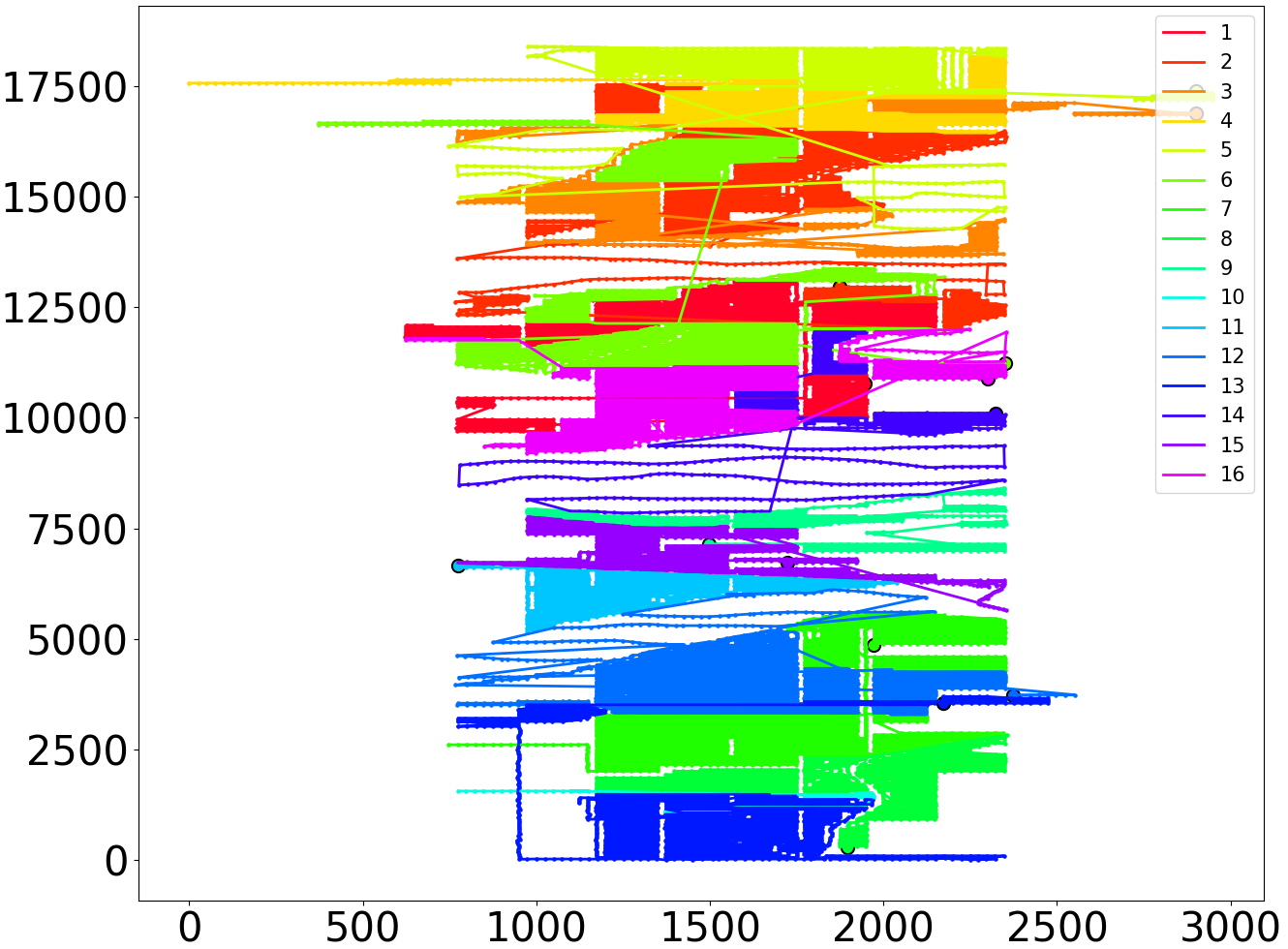}
\label{fig_route_D2_a}
}
\subfigure[Expert local routes]{
\includegraphics[width=0.25\linewidth]{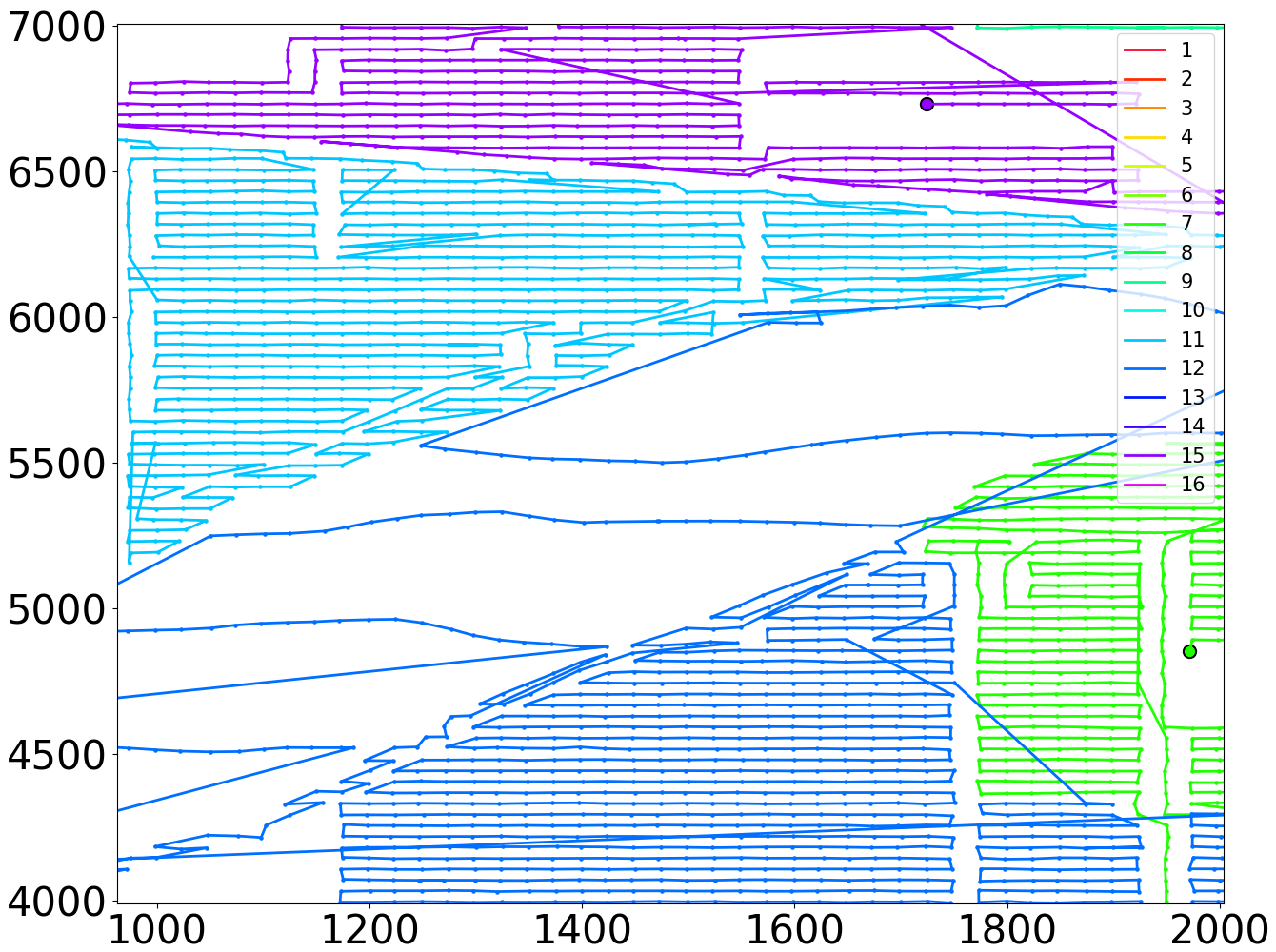}
\label{fig_route_D2_b}
}
\subfigure[Expert local routes]{
\includegraphics[width=0.25\linewidth]{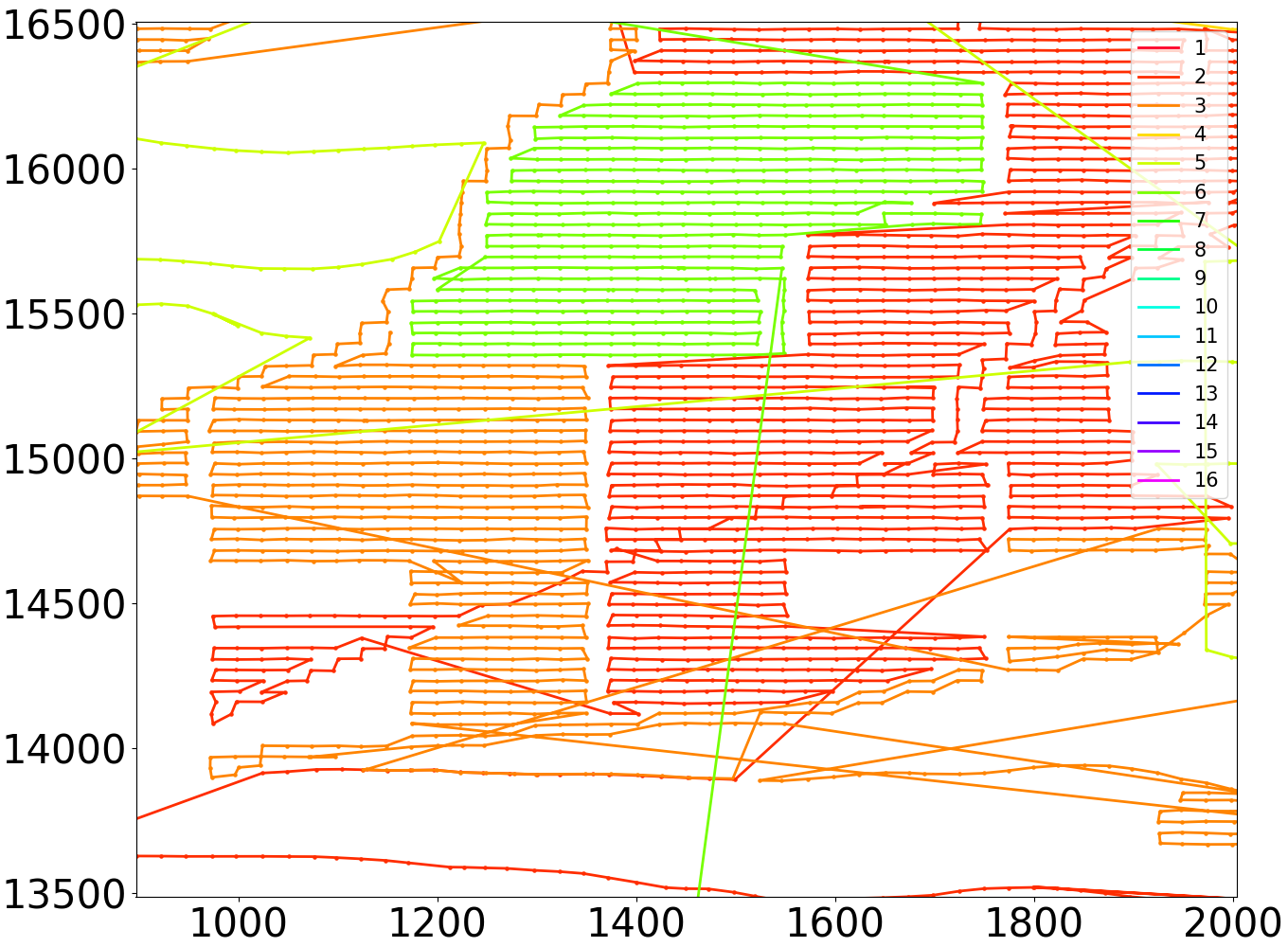}
\label{fig_route_D2_c}
}

\subfigure[DasMCTS global routes]{
\includegraphics[width=0.25\linewidth]{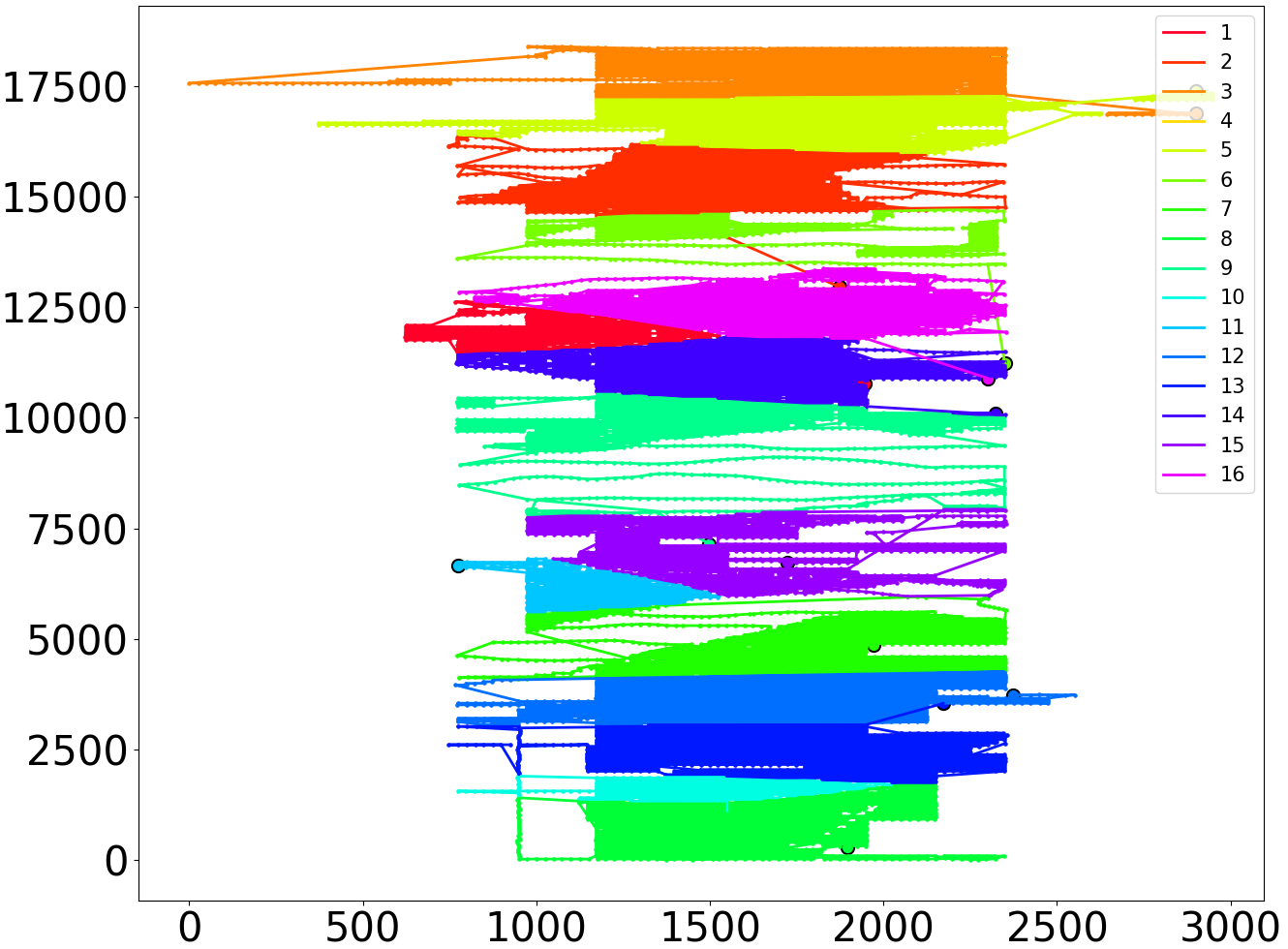}
\label{fig_route_D2_d}
}
\subfigure[DasMCTS local routes]{
\includegraphics[width=0.25\linewidth]{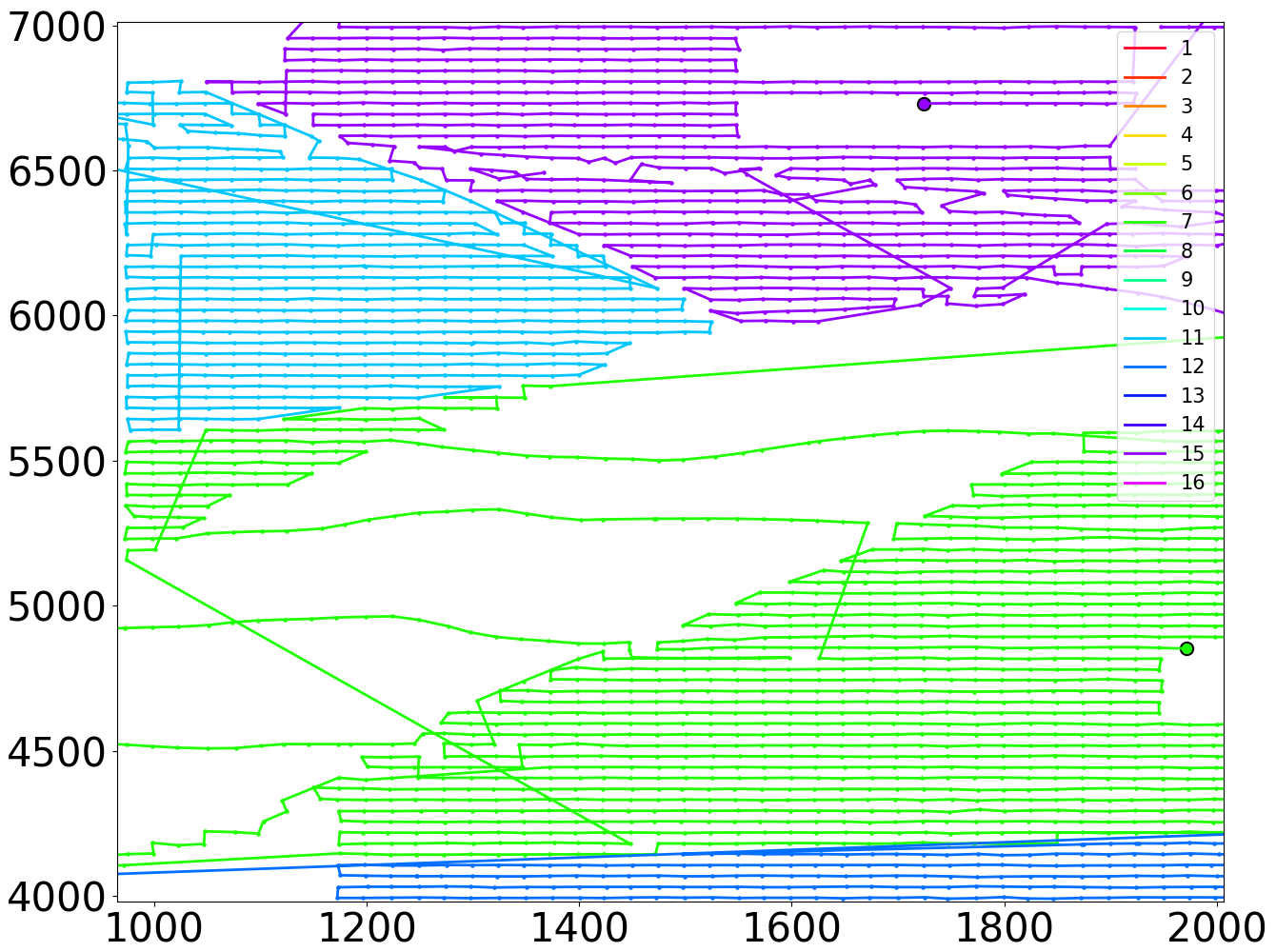}
\label{fig_route_D2_e}
}
\subfigure[DasMCTS local routes]{
\includegraphics[width=0.25\linewidth]{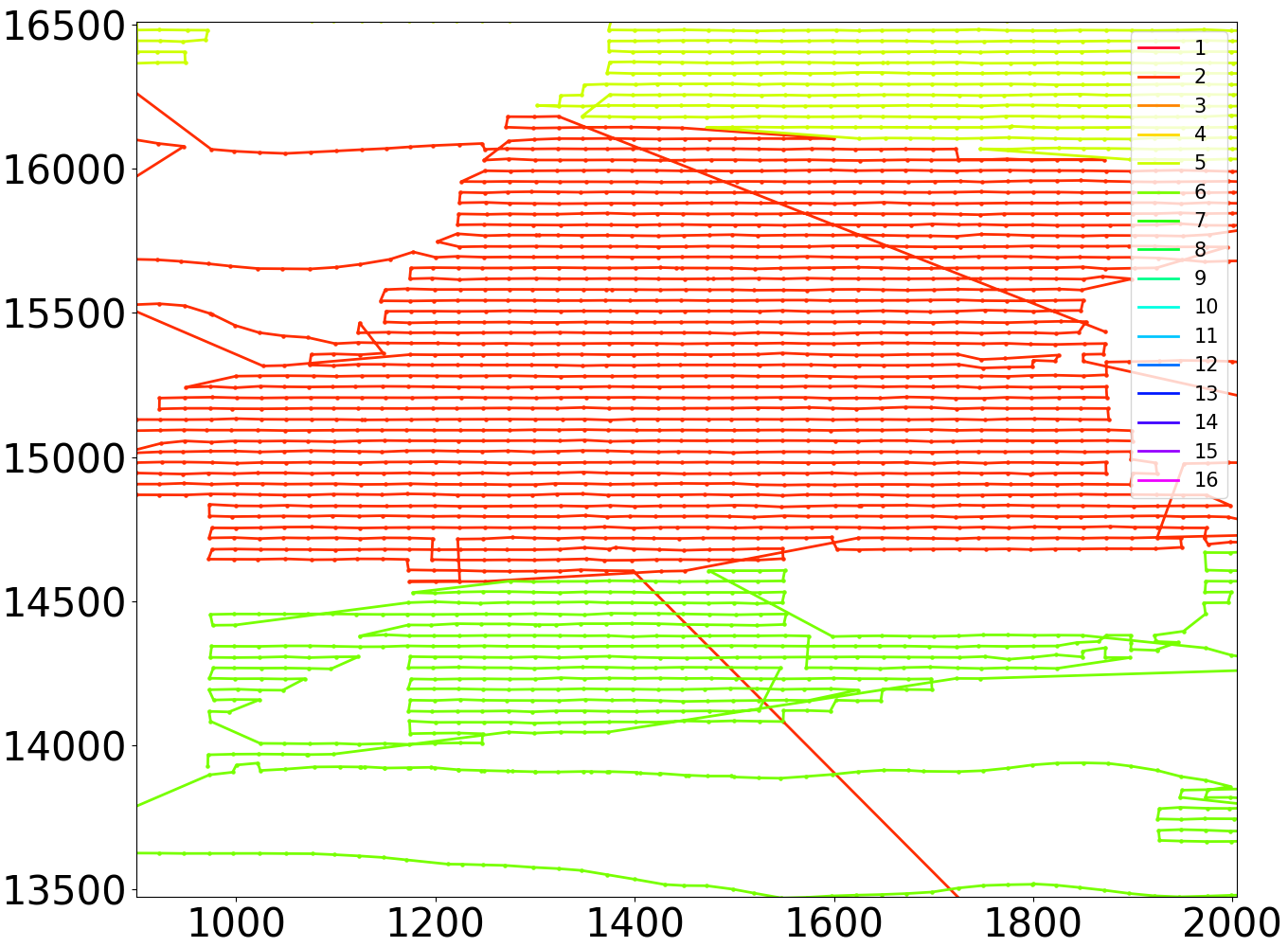}
\label{fig_route_D2_f}
}
\caption{Planned routes on D6.}
\label{fig_route_D2}
\end{figure}

Figs. \ref{fig_route_D1} and \ref{fig_route_D2} visualize representative routing results. Both expert-designed routes and DasMCTS routes generally follow seismic source lines in regular regions, reflecting the underlying spatial structure of the survey area. In more complex local regions, however, expert-designed routes tend to contain more frequent directional changes. DasMCTS produces smoother local trajectories with fewer bends, which is beneficial for field implementation. The visualization also shows that depot locations and relative cluster size constraints strongly affect the resulting task partition. For example, in Fig. \ref{fig_route_D1_d}, vibrator 13 travels more than 2 km from its depot to the assigned source points, indicating that non-uniform source point distributions can make depot-constrained clustering challenging.

\subsection{Ablation studies}
This section presents ablation studies to evaluate the main components of the proposed method. We first examine the effects of the CDA clustering procedure and the TD-aware scheduling module. We then analyze the sensitivity of DasMCTS to key MCTS parameters.

\subsubsection{Clustering methods}
\begin{figure}
\centering
\subfigure[Cop-KMeans on S$2\_10\_100$]{
\includegraphics[width=0.3\linewidth]{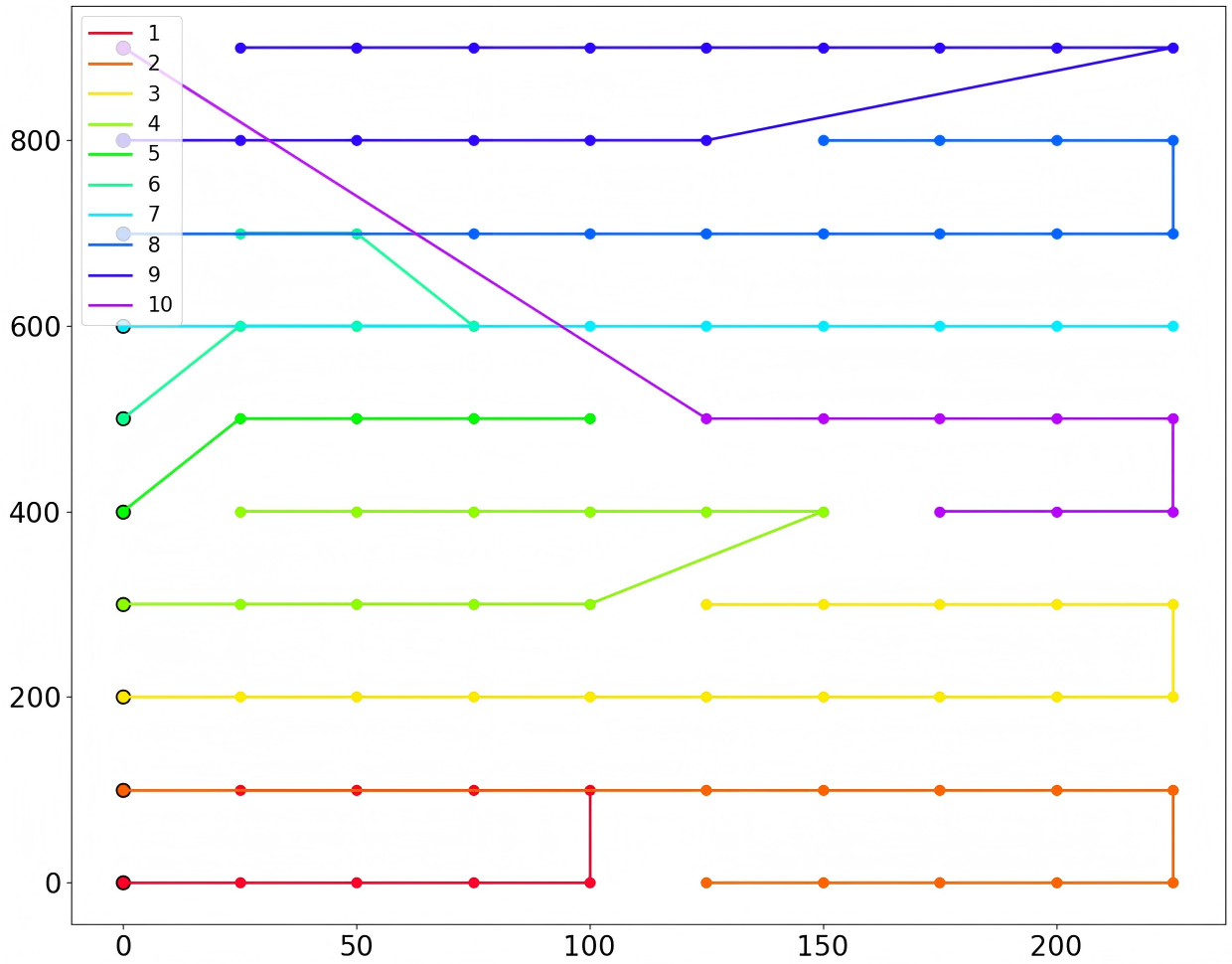}
\label{fig_clustering_comparison_a}
}
\subfigure[CDA on S$2\_10\_100$]{
\includegraphics[width=0.3\linewidth]{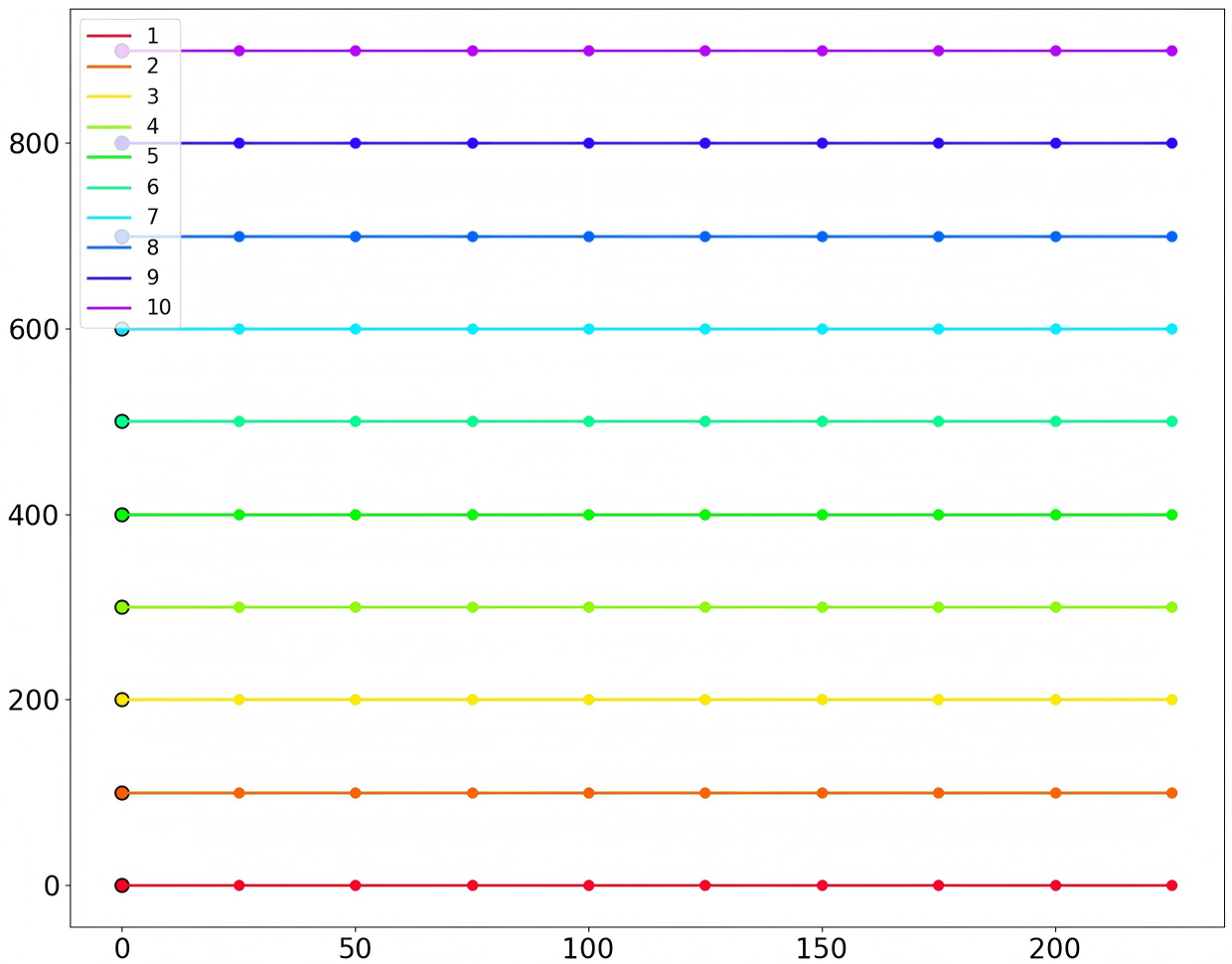}
\label{fig_clustering_comparison_b}
}

\subfigure[Cop-KMeans on S$3\_10\_100$]{
\includegraphics[width=0.3\linewidth]{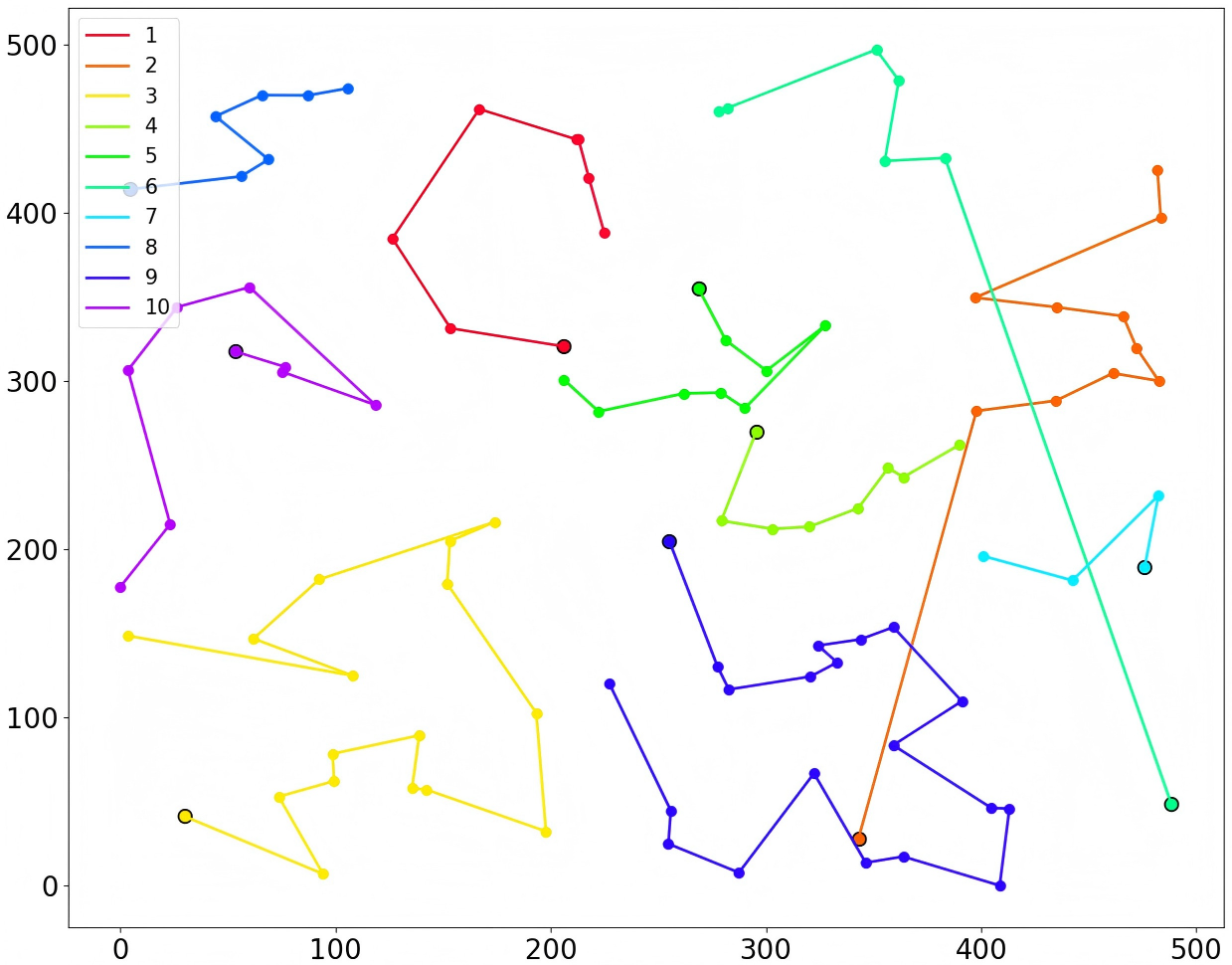}
\label{fig_clustering_comparison_c}
}
\subfigure[CDA on S$3\_10\_100$]{
\includegraphics[width=0.3\linewidth]{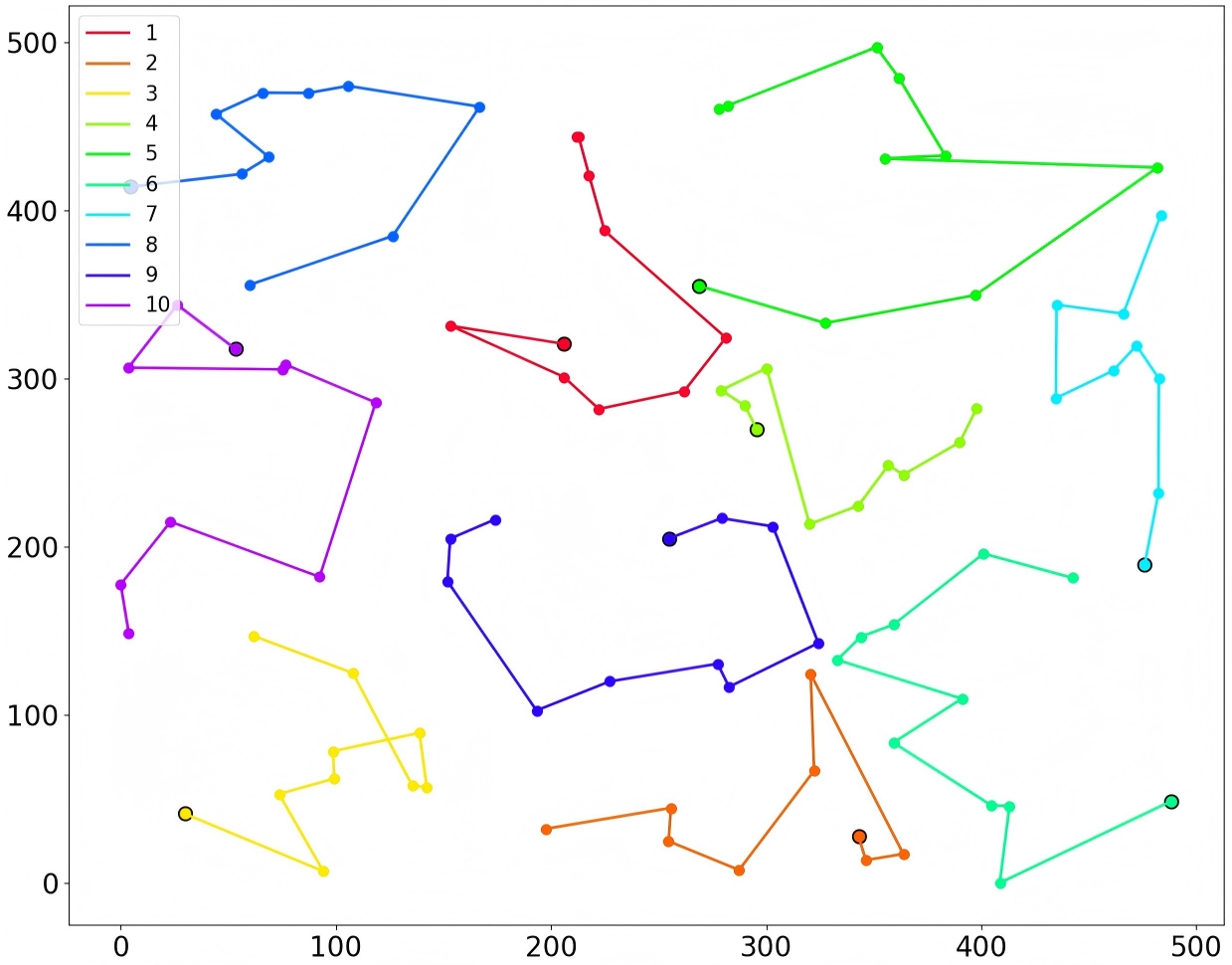}
\label{fig_clustering_comparison_d}
}
\caption{Clustering and routing results obtained by Cop-KMeans and CDA on two synthetic datasets.}
\label{fig_clustering_comparison}
\end{figure}

To evaluate the effectiveness of CDA, we compare it with Cop-KMeans on two synthetic datasets. For CDA, an equal relative cluster size ratio is imposed to balance the workload among vibrators. The resulting clustering and routing patterns are shown in Fig. \ref{fig_clustering_comparison}. 

For S$2\_10\_100$, where source points are arranged in a regular grid, the clustering result should ideally preserve the source line structure while assigning comparable workloads to different vibrators. As shown in Fig. \ref{fig_clustering_comparison_b}, CDA produces more regular and balanced clusters, with routes that largely follow the horizontal source lines. In contrast, Cop-KMeans is more sensitive to geometric proximity, which may lead to less regular partitions and additional cross-line movements. 

For S$3\_10\_100$, where source points are randomly distributed, workload balance becomes more difficult to maintain. Without an explicit relative cluster size constraint, Cop-KMeans may generate imbalanced clusters, causing some vibrators to be assigned substantially more source points than others. This imbalance can further increase the maximum completion time in the subsequent routing and scheduling stage. By comparison, CDA yields more balanced clusters while maintaining spatial compactness, demonstrating its ability to jointly account for depot assignment and workload balance.

\subsubsection{Time scheduling methods}
The scheduling subproblem can be viewed as a variant of the job shop scheduling problem (JSSP) \citep{Review_JSSP}, where each vibrator corresponds to a job, and the source points assigned to it correspond to ordered operations. To evaluate the effectiveness of the proposed scheduling formulation, we compare TD-MILP and TD-MILP-C with eight classical priority dispatching rules (PDRs), as summarized in Table \ref{tab_PDRs}. In addition, two metaheuristic baselines, GA and PSO, are implemented for comparison. The completion time $\mathrm{T}_\mathrm{C}$ is reported in seconds for all methods.

\begin{table}
\centering
\caption{Definitions of the PDRs.}
\label{tab_PDRs}
\begin{tabular}{@{}ll@{}}
	\toprule
	Name & Description\\
	\midrule
	First in first out (FIFO) & Select the job with the earliest release time. \\
	Last in first out (LIFO) & Select the job with the latest release time. \\
	Most operations remaining (MOR) & Select the job with the most operations remaining. \\
	Least operations remaining (LOR) & Select the job with the least operations remaining. \\
	Shortest processing time (SPT) & Select the job with the shortest processing time. \\
	Longest processing time (LPT) & Select the job with the longest processing time. \\
	Most work remaining (MWKR) & Select the job with the most work remaining. \\
	Least work remaining (LWKR) & Select the job with the least work remaining. \\
	\bottomrule
\end{tabular}
\end{table}

Table \ref{tab_simulation_1} reports the results on synthetic dataset 1, where the TD constraints are relatively relaxed. Both TD-MILP and TD-MILP-C obtain the best completion times on all instances. However, TD-MILP-C reduces the CPU time from 229.10 s to 5.66 s, corresponding to a 97.5\% reduction. These results show that the compact vectorized formulation preserves solution quality while greatly improving computational efficiency.

\begin{table}
\centering
\caption{Results on synthetic dataset 1.}
\label{tab_simulation_1}
	\begin{tabular}{@{}ccccccccc@{}}
		\toprule
		\multirow{2}{*}{Method} & \multicolumn{2}{c}{S$1\_5\_20$} && \multicolumn{2}{c}{S$1\_10\_50$} && \multicolumn{2}{c}{S$1\_10\_100$}\\
		\cline{2-3} \cline{5-6} \cline{8-9} 
		& $\mathrm{T}_\mathrm{C}$ & $\mathrm{T}_\mathrm{CPU}$ && $\mathrm{T}_\mathrm{C}$ & $\mathrm{T}_\mathrm{CPU}$ && $\mathrm{T}_\mathrm{C}$ & $\mathrm{T}_\mathrm{CPU}$\\
		\midrule
		FIFO & 64.90 & 0.02 && 82.78 & 0.05 && 157.78 & 0.09 \\
		LIFO & 240.00 & 0.02 && 615.00 & 0.05 && 1365.00 & 0.09 \\
		MOR & 75.28 & 0.02 && 106.43 & 0.05 && 211.02 & 0.09 \\
		LOR & 240.00 & 0.02 && 615.00 & 0.04 && 1365.00 & 0.09 \\
		SPT & 130.80 & 0.02 && 229.20 & 0.04 && 463.90 & 0.10 \\
		LPT & 130.80 & 0.02 && 229.20 & 0.04 && 463.90 & 0.09 \\
		MWKR & 74.13 & 0.02 && 102.25 & 0.04 && 199.92 & 0.09 \\
		LWKR & 240.00 & 0.02 && 615.00 & 0.04 && 1365.00 & 0.09 \\
		GA & 62.50 & 12.32 && 77.50 & 80.69 && 157.50 & 100.74 \\
		PSO & 67.50 & 5.29 && 97.50 & 45.90 && 202.50 & 67.25 \\
		TD-MILP & 62.50 & 2.13 && 77.50 & 17.84 && 152.50 & 229.10 \\
		TD-MILP-C & 62.50 & 0.19 && 77.50 & 1.23 && 152.50 & 5.66 \\
		\bottomrule
	\end{tabular}
\end{table}

Table \ref{tab_simulation_2} presents the results on synthetic dataset 2, where the TD constraints are more stringent. The increased conflict density makes the scheduling problem significantly harder. Under this setting, TD-MILP-C obtains the best completion times among all methods. On S$2\_10\_50$, it reduces $\mathrm{T}_\mathrm{C}$ by 29.36\% compared with TD-MILP. Moreover, when the problem size increases to 100 source points, TD-MILP fails to find a feasible solution within the 600 s time limit, whereas TD-MILP-C still returns a feasible solution with the lowest completion time. This demonstrates the superior scalability of the compact formulation under dense TD rule constraints. In addition, GA provides competitive completion times but requires substantially longer computational time than TD-MILP-C on small-sized instances.

\begin{table}
\centering
\caption{Results on synthetic dataset 2.}
\label{tab_simulation_2}
		\begin{tabular}{@{}ccccccccc@{}}
			\toprule
			\multirow{2}{*}{Method} & \multicolumn{2}{c}{S$2\_5\_20$} && \multicolumn{2}{c}{S$2\_10\_50$} && \multicolumn{2}{c}{S$2\_10\_100$}\\
			\cline{2-3} \cline{5-6} \cline{8-9} 
			& $\mathrm{T}_\mathrm{C}$ & $\mathrm{T}_\mathrm{CPU}$ && $\mathrm{T}_\mathrm{C}$ & $\mathrm{T}_\mathrm{CPU}$ && $\mathrm{T}_\mathrm{C}$ & $\mathrm{T}_\mathrm{CPU}$\\
			\midrule
			FIFO & 72.82 & 0.02 && 120.25 & 0.04 && 226.76 & 0.09 \\
			LIFO & 211.64 & 0.02 && 527.76 & 0.04 && 1147.99 & 0.09 \\
			MOR & 88.19 & 0.02 && 144.03 & 0.04 && 283.47 & 0.09 \\
			LOR & 211.64 & 0.02 && 527.76 & 0.05 && 1147.99 & 0.09 \\
			SPT & 129.15 & 0.02 && 232.18 & 0.05 && 463.51 & 0.09 \\
			LPT & 129.15 & 0.02 && 232.18 & 0.05 && 463.51 & 0.09 \\
			MWKR & 87.23 & 0.02 && 142.00 & 0.05 && 277.11 & 0.09 \\
			LWKR & 211.64 & 0.02 && 527.76 & 0.05 && 1147.99 & 0.09 \\
			GA & 64.03 & 13.98 && 99.26 & 82.37 && 209.37 & 174.52 \\
			PSO & 69.07 & 6.84 && 108.99 & 36.00 && 237.04 & 68.87 \\
			TD-MILP & 66.10 & 600.00 && 111.51 & 600.00 && - & 600.00 \\
			TD-MILP-C & 64.03 & 0.48 && 78.77 & 23.31 && 148.14 & 600.00 \\
			\bottomrule
		\end{tabular}
\end{table}

Table \ref{tab_simulation_3} reports the results on synthetic dataset 3, where source points are randomly distributed. TD-MILP-C achieves the best performance in $\mathrm{T}_\mathrm{C}$ across all instances. For S$3\_10\_50$, it obtains the same $\mathrm{T}_\mathrm{C}$ as GA while reducing the CPU time by 94.2\%. Compared with TD-MILP, TD-MILP-C reduces the CPU time from 600 s to 4.04 s on this instance, corresponding to a 99.3\% reduction. For S$3\_10\_100$, TD-MILP fails within the time limit, while TD-MILP-C still provides the best completion time. These results confirm that TD-MILP-C is robust across both regular and random source point layouts.

\begin{table}
	\centering
	\caption{Results on synthetic dataset 3.}
	\label{tab_simulation_3}
			\begin{tabular}{@{}ccccccccc@{}}
				\toprule
				\multirow{2}{*}{Method} & \multicolumn{2}{c}{S$3\_5\_20$} && \multicolumn{2}{c}{S$3\_10\_50$} && \multicolumn{2}{c}{S$3\_10\_100$}\\
				\cline{2-3} \cline{5-6} \cline{8-9}
				& $\mathrm{T}_\mathrm{C}$ & $\mathrm{T}_\mathrm{CPU}$ && $\mathrm{T}_\mathrm{C}$ & $\mathrm{T}_\mathrm{CPU}$ && $\mathrm{T}_\mathrm{C}$ & $\mathrm{T}_\mathrm{CPU}$\\
				\midrule
				FIFO & 131.04 & 0.03 && 155.97 & 0.07 && 243.43 & 0.09 \\
				LIFO & 371.38 & 0.04 && 839.13 & 0.10 && 1504.47 & 0.09 \\
				MOR & 129.20 & 0.04 && 168.22 & 0.10 && 293.70 & 0.09 \\
				LOR & 371.38 & 0.03 && 839.13 & 0.10 && 1504.47 & 0.09 \\
				SPT & 247.47 & 0.04 && 409.97 & 0.10 && 899.60 & 0.09 \\
				LPT & 326.83 & 0.04 && 779.67 & 0.05 && 1436.17 & 0.09 \\
				MWKR & 118.60 & 0.04 && 155.61 & 0.04 && 229.23 & 0.09 \\
				LWKR & 357.11 & 0.04 && 838.27 & 0.04 && 1512.07 & 0.09 \\
				GA & 111.73 & 8.99 && 121.98 & 69.53 && 209.35 & 167.80 \\
				PSO & 111.73 & 6.22 && 133.52 & 52.04 && 261.85 & 88.59 \\
				TD-MILP & 111.73 & 9.95 && 130.61 & 600.00 && $-$ & 600.00 \\
				TD-MILP-C & 111.73 & 0.11 && 121.98 & 4.04 && 201.17 & 600.00 \\
				\bottomrule
			\end{tabular}
	\end{table}
	
	Overall, the results show that TD-MILP-C consistently preserves or improves the scheduling quality of TD-MILP while substantially reducing computational time. It is therefore adopted as the default scheduling evaluator in DasMCTS for estimating route completion times under TD rule constraints.
	
	\subsubsection{Routing parameters}
	\begin{figure}
		\centering
		\subfigure[$K_{\text{nb}}=5$, $H_{\text{roll}}=1$]{
			\includegraphics[width=0.3\linewidth]{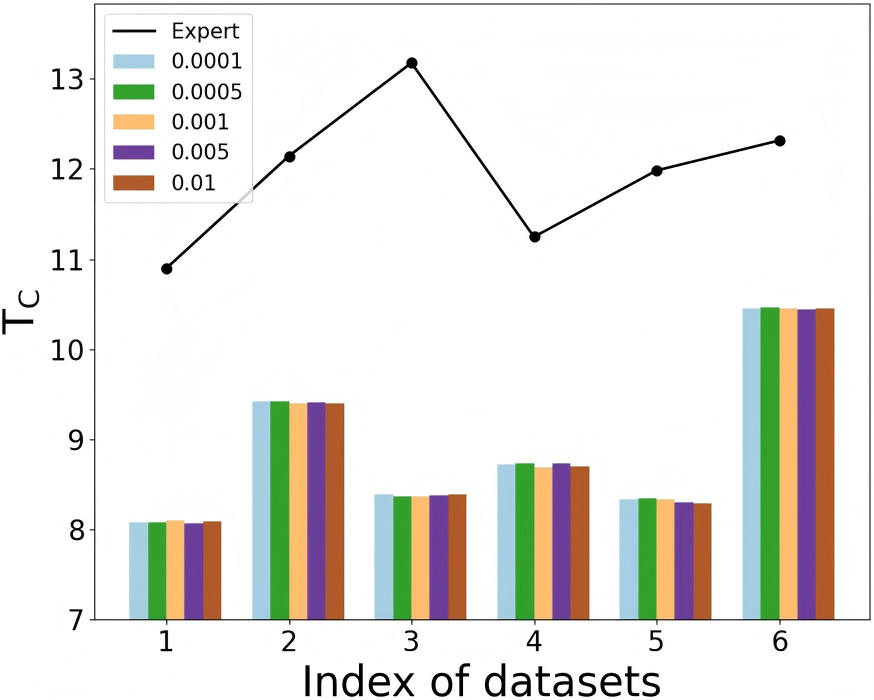}
		}
		\subfigure[$K_{\text{nb}}=10$, $H_{\text{roll}}=2$]{
			\includegraphics[width=0.3\linewidth]{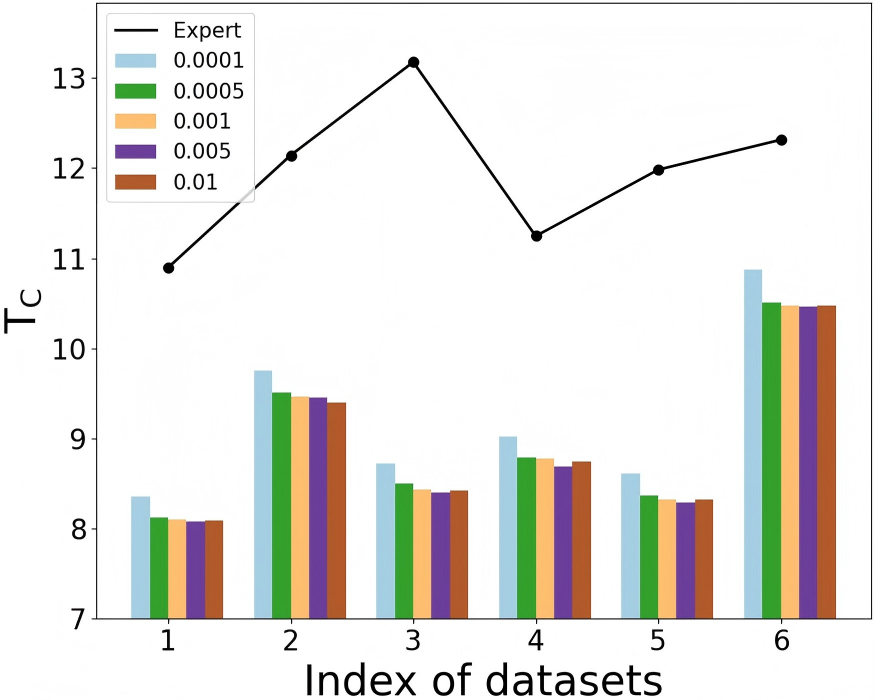}
		}
		\subfigure[$K_{\text{nb}}=20$, $H_{\text{roll}}=3$]{
			\includegraphics[width=0.3\linewidth]{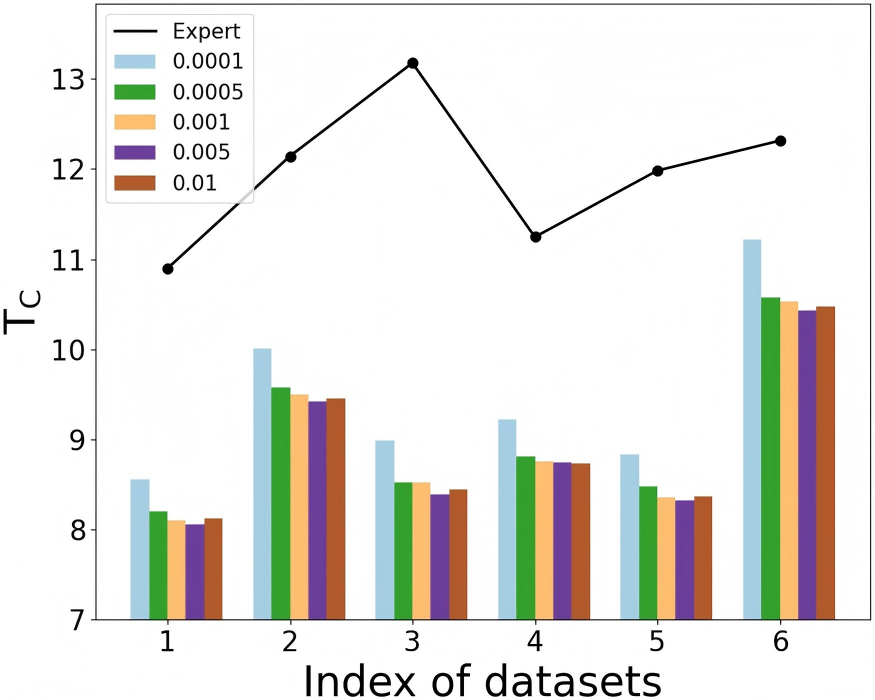}
		}
		\caption{$\mathrm{T}_\mathrm{C}$ under different routing parameter settings.}
		\label{fig_neighbor_temperature}
	\end{figure}
	
	\begin{figure}
		\centering
		\subfigure[$K_{\text{nb}}=5$, $H_{\text{roll}}=1$]{
			\includegraphics[width=0.3\linewidth]{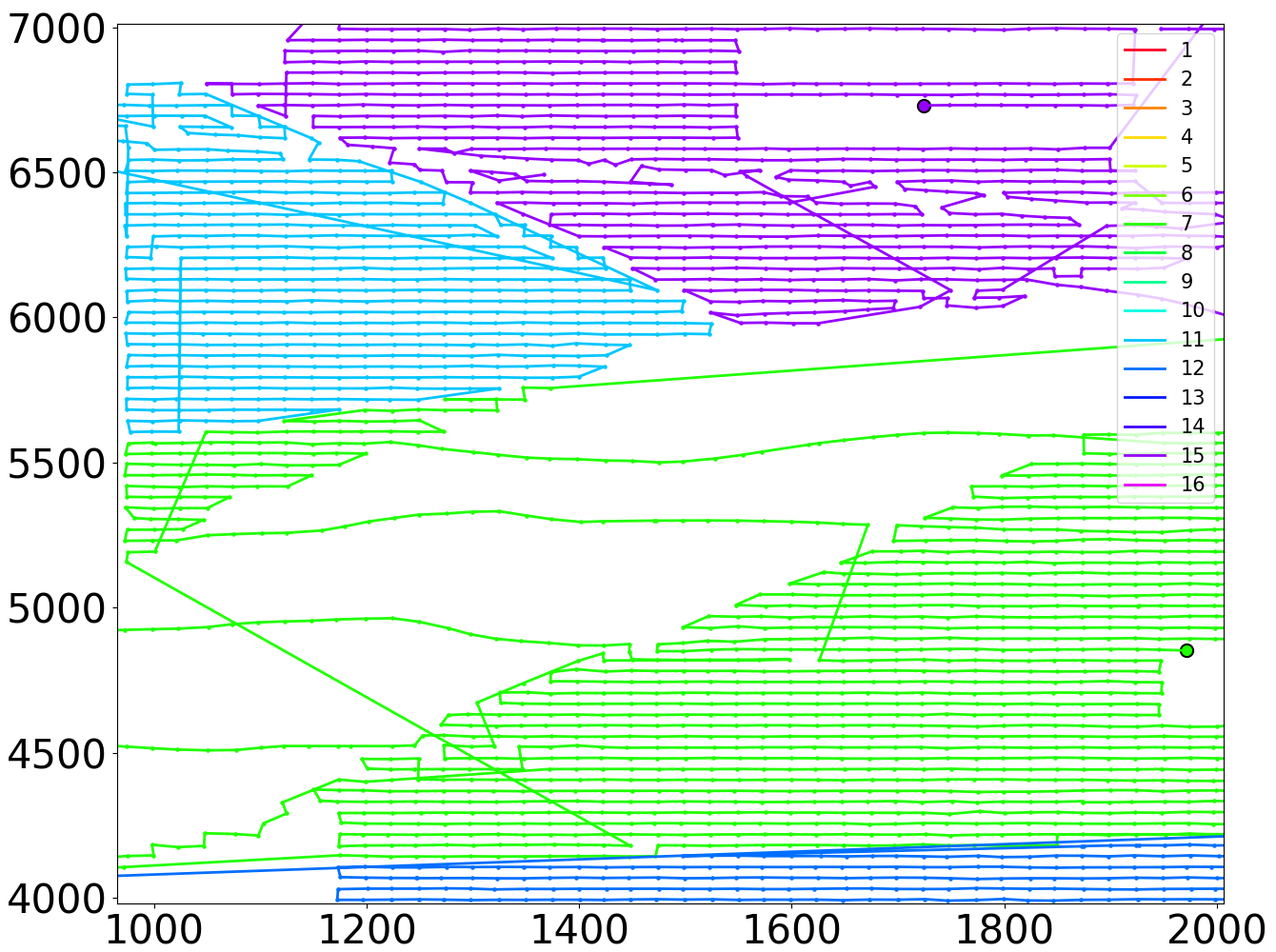}
		}
		\subfigure[$K_{\text{nb}}=10$, $H_{\text{roll}}=2$]{
			\includegraphics[width=0.3\linewidth]{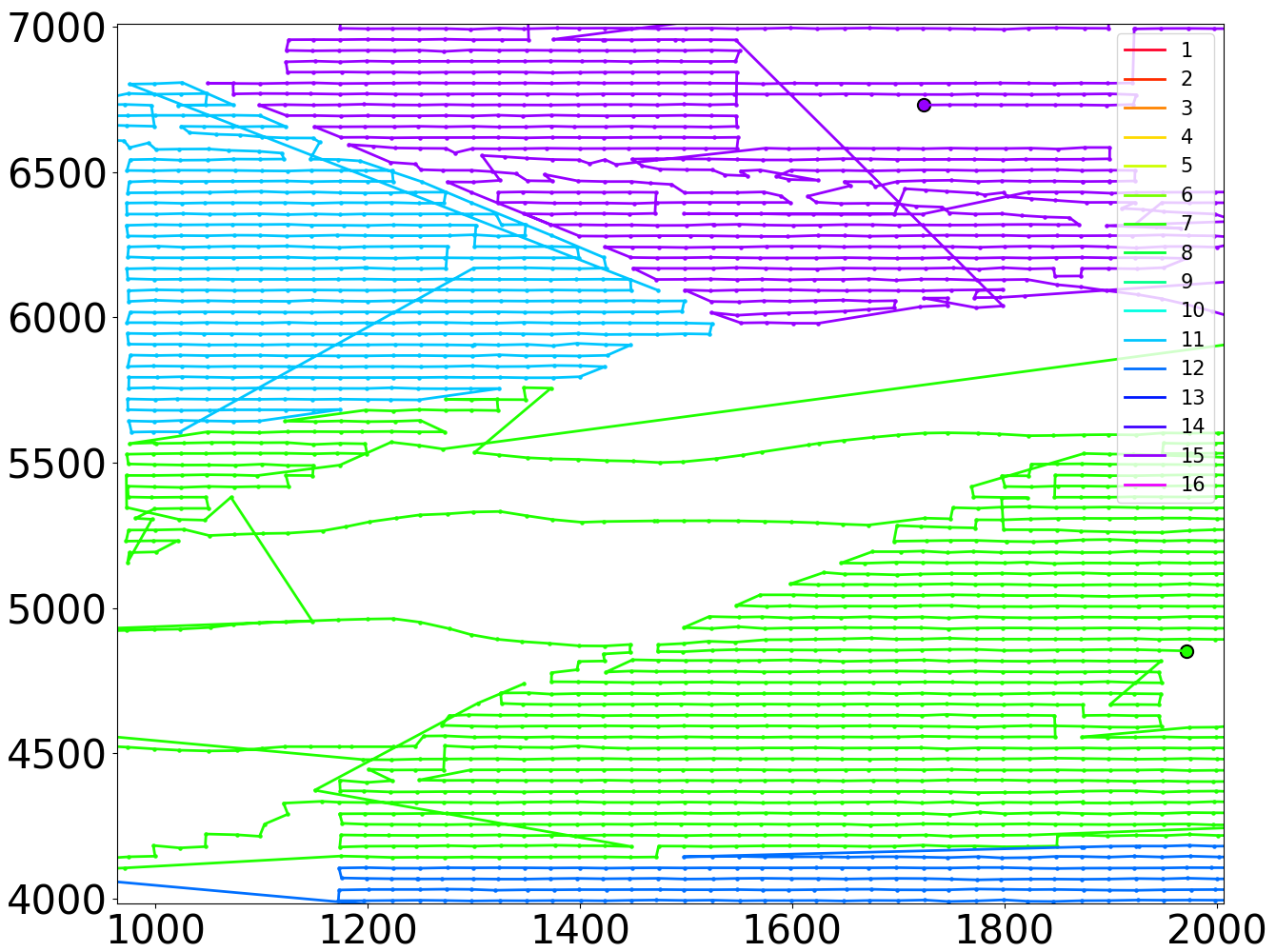}
		}
		\subfigure[$K_{\text{nb}}=20$, $H_{\text{roll}}=3$]{
			\includegraphics[width=0.3\linewidth]{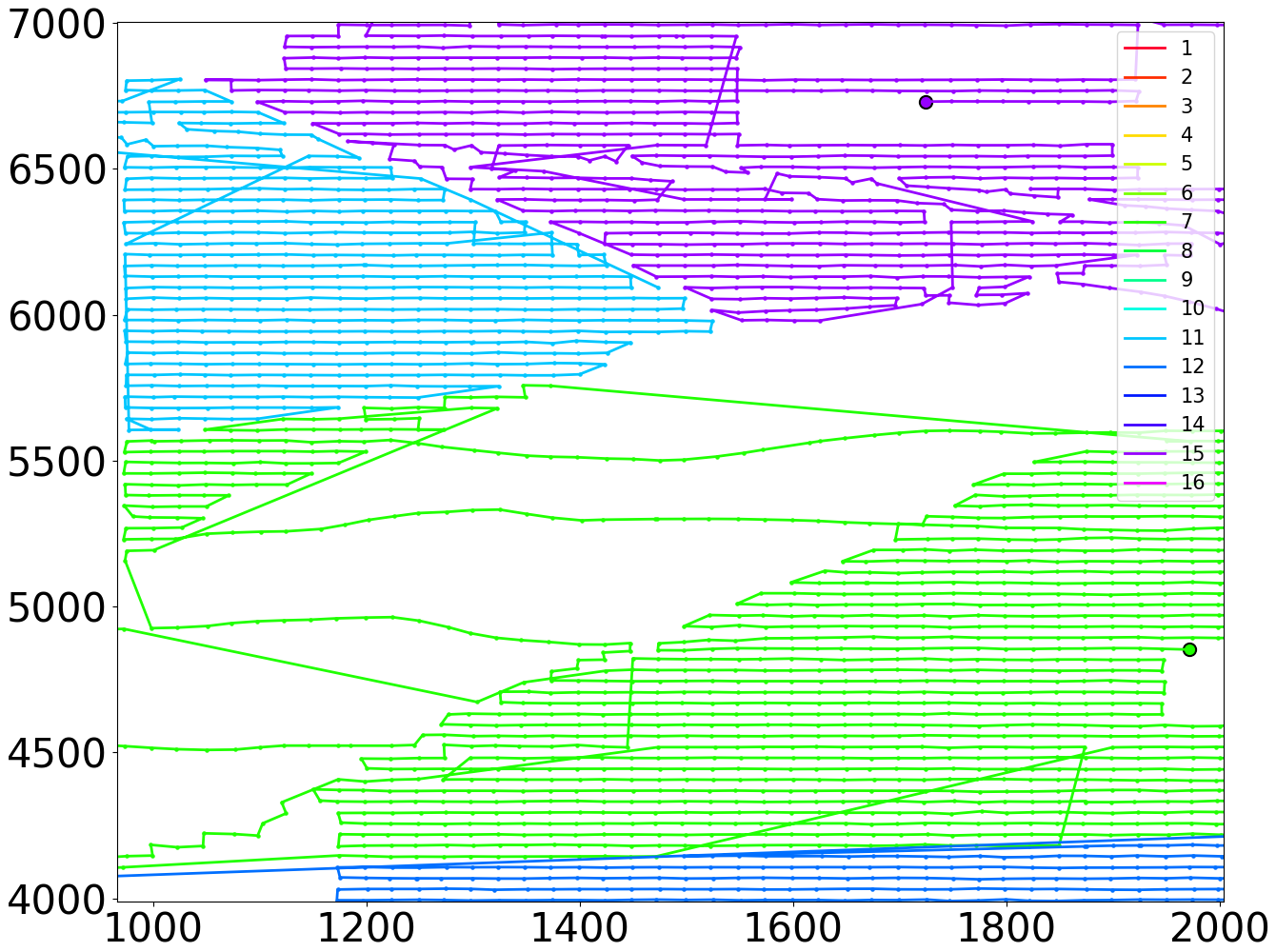}
		}
		\caption{Local routes generated by DasMCTS under different neighbor configurations.}
		\label{fig_route_compare}
	\end{figure}
	
	The performance of DasMCTS is affected by three key routing parameters: the view size $K_{\text{nb}}$, the planning horizon $H_{\text{roll}}$, and the smoothing parameter $\tau$. The pair $(K_{\text{nb}}, H_{\text{roll}})$ determines the size of the local search space, where $K_{\text{nb}}$ specifies the number of candidate source points at each local search stage and $H_{\text{roll}}$ defines the length of the route segment. The temperature parameter $\tau$ controls the exploration-exploitation tradeoff in the transition probability used by MCTS. We evaluate three neighbor configurations, $(K_{\text{nb}}, H_{\text{roll}})\in\left\{(5,1), (10,2), (20,3)\right\}$, under five temperature values, $\tau\in\left\{0.0001, 0.0005, 0.001, 0.005, 0.01\right\}$. The results are shown in Fig. \ref{fig_neighbor_temperature}.
	
	For $(K_{\text{nb}}, H_{\text{roll}})=(5,1)$, DasMCTS exhibits stable performance across different temperature values. When larger neighbor configurations are used, the performance becomes more sensitive to $\tau$. This is because a larger candidate set and a longer planning horizon increase the branching factor of the search tree, making the sampling results more dependent on the transition probability. Overall, $\tau=0.005$ provides the best and most stable performance across the tested configurations. Therefore, $K_{\text{nb}}=5$, $H_{\text{roll}}=1$ and $\tau=0.005$ are adopted as the default parameter settings.
	
	Fig. \ref{fig_route_compare} further visualizes the local routes generated under different neighbor configurations. When $H_{\text{roll}}=1$, the generated routes contain fewer directional changes and better follow the source line structure, especially in the central region of the survey area. In contrast, larger neighbor configurations with $H_{\text{roll}}=2$ and $H_{\text{roll}}=3$ may introduce additional turns and longer routes. Although a longer horizon provides more lookahead information, it also enlarges the local search space and may reduce the stability of route construction. These results indicate that a short-horizon configuration is more suitable for efficient localized planning in the considered large-scale field setting.

	\subsection{Visualization strategy}
	\begin{figure}
		\centering
		\includegraphics[width=0.23\linewidth]{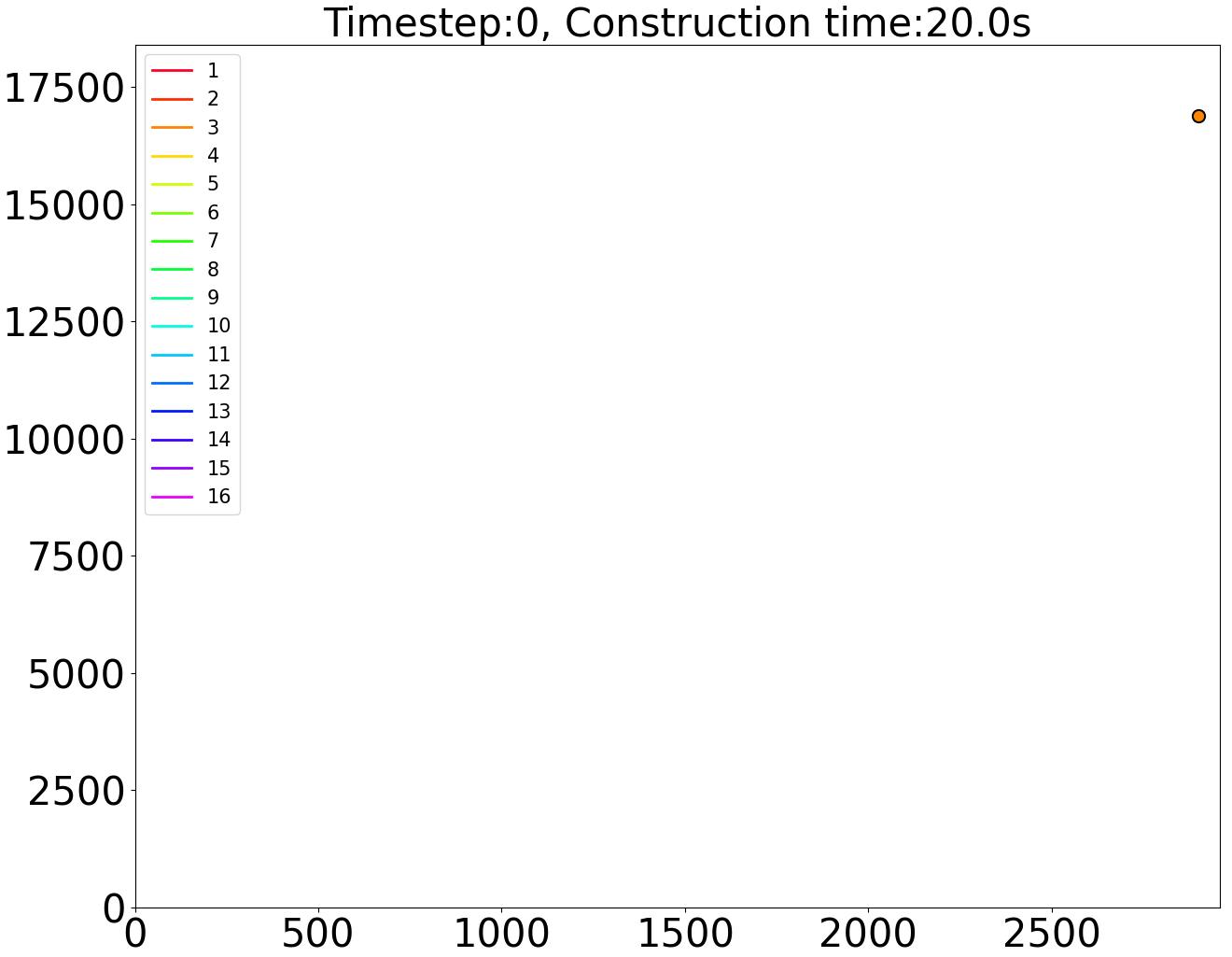}
		\includegraphics[width=0.23\linewidth]{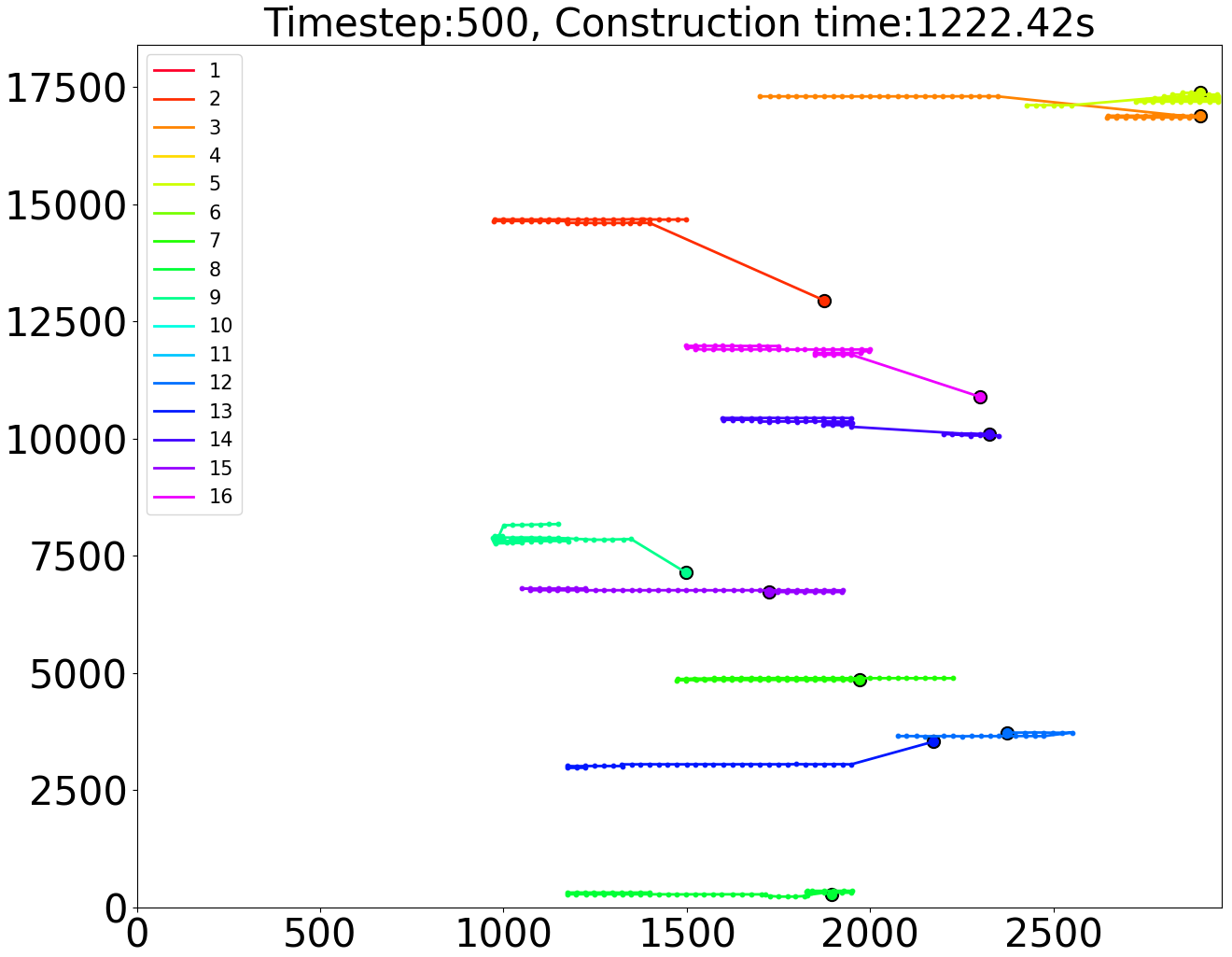}
		\includegraphics[width=0.23\linewidth]{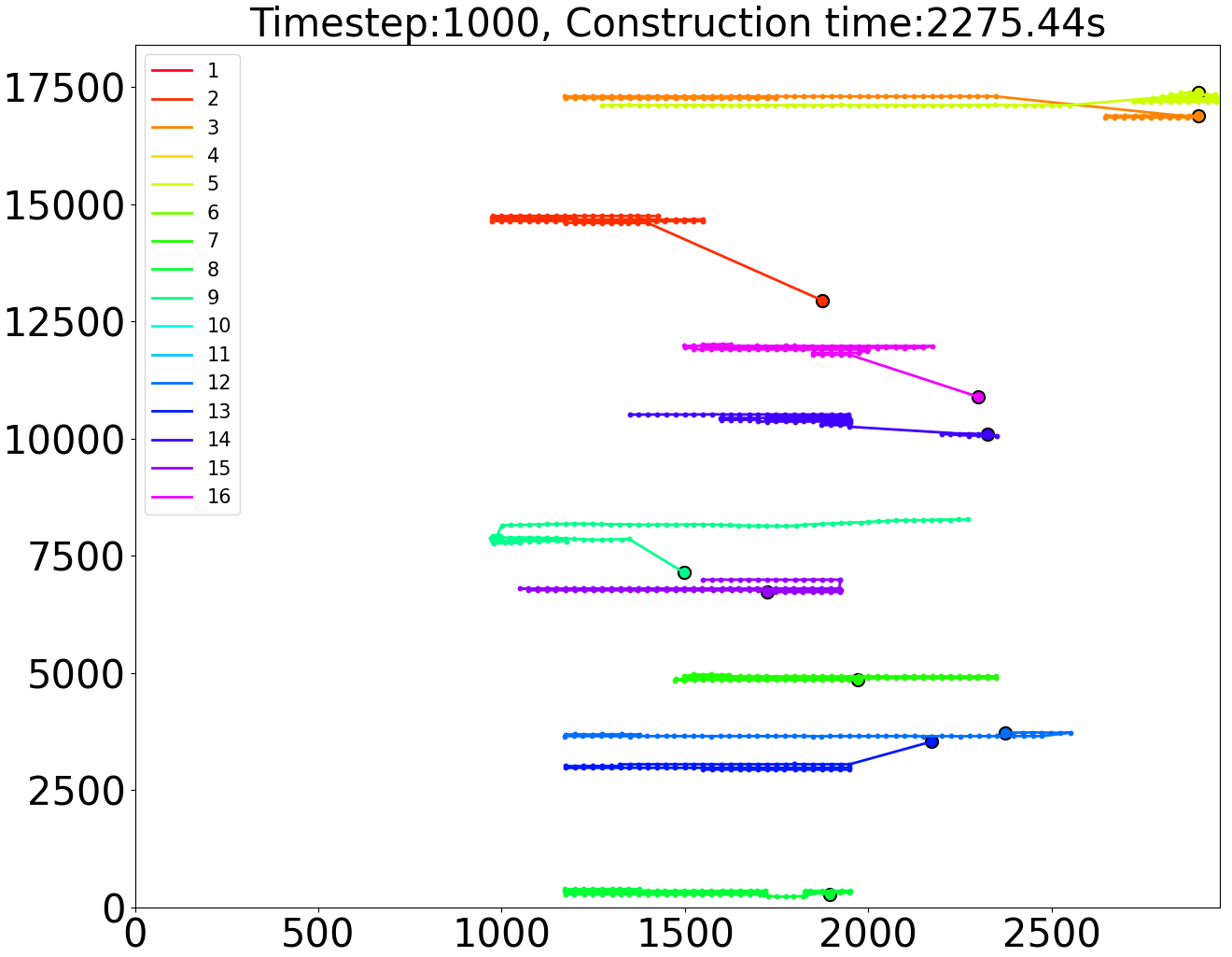}
		\includegraphics[width=0.23\linewidth]{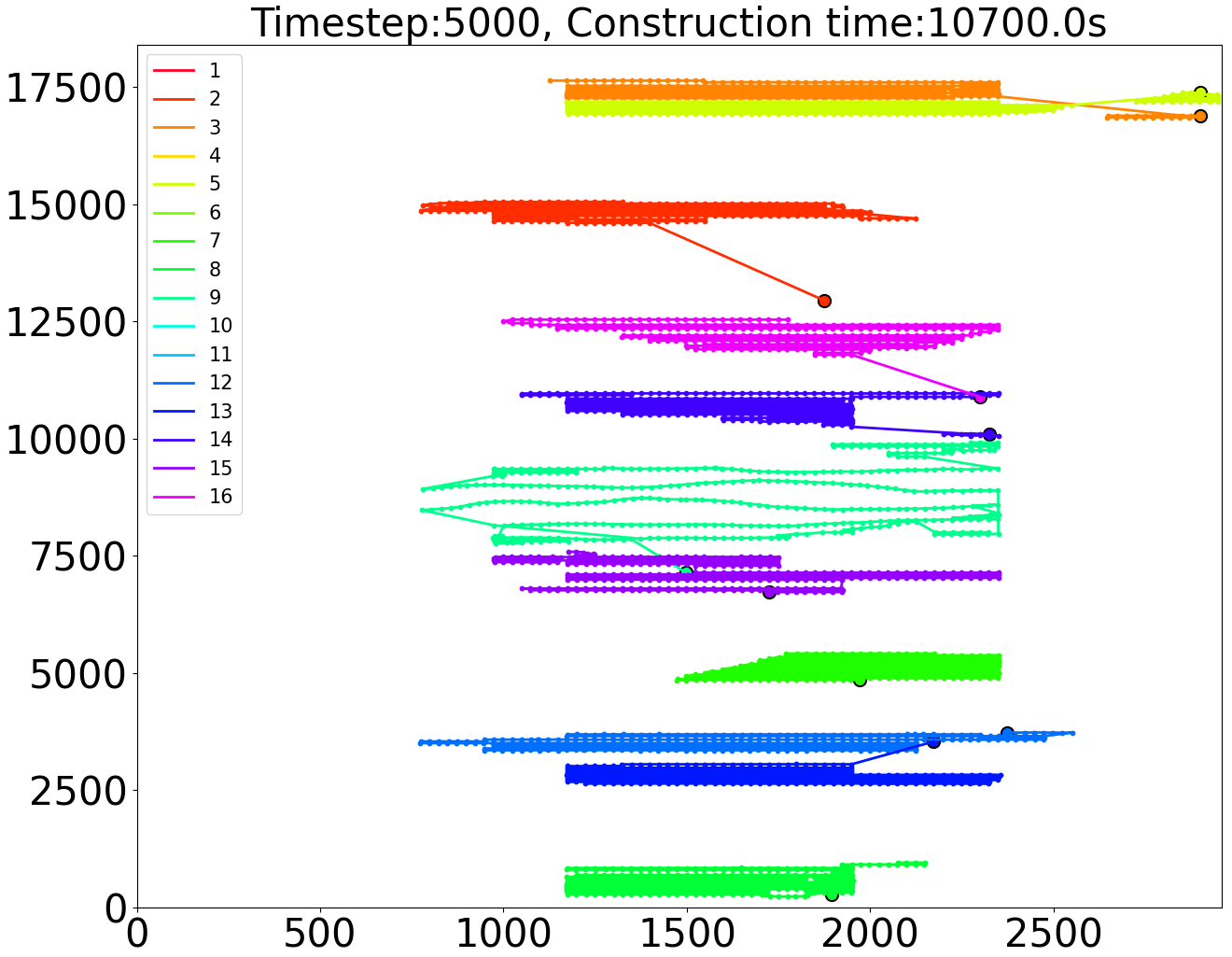}
		\caption{Real-time visualization of planned routes and the corresponding construction timeline.}
		\label{fig_video}
	\end{figure}
	
	The rolling-horizon structure of DasMCTS naturally supports real-time visualization of routing and scheduling results. Based on the proposed framework, we develop a visualization strategy that displays the planned routes together with the corresponding construction timeline, as shown in Fig. \ref{fig_video}. This enables continuous monitoring of source point activation sequences, route progress, and accumulated operation time during field execution.
	
	Unlike global routing heuristics that typically generate complete routes before scheduling evaluation, DasMCTS produces route segments and scheduling feedback iteratively. Therefore, partial routes and their associated completion time estimates can be updated during the planning process. This feature makes the proposed framework more suitable for dynamic field operations, where route adjustment and operational monitoring are required.
	
	\section{Conclusion and future work}
	This paper proposes a two-stage optimization framework for large-scale multi-vibrator routing and activation-time scheduling problems with TD rule constraints. In the first stage, a CDA clustering method is developed to decompose the original problem into subproblems subject to depot assignment and relative cluster size constraints. In the second stage, localized route construction is performed using a decentralized MCTS framework. During the search process, a TD-aware scheduling model is embedded into the route evaluation procedure, and the resulting completion time is converted into a reward signal to guide route exploration. Experimental results on six field vibroseis acquisition datasets show that the proposed DasMCTS framework can generate high-quality routing and scheduling solutions under TD rule constraints. Compared with expert-designed routes, DasMCTS substantially reduces the maximum completion time while maintaining competitive route lengths. Compared with classical heuristics and metaheuristic baselines, it provides a favorable tradeoff between solution quality and computational efficiency. These results demonstrate that integrating localized route construction with TD-aware scheduling evaluation is effective for large-scale vibroseis acquisition operations. The main contribution of this study lies in the explicit integration of distance-dependent spatiotemporal constraints into multi-vibrator routing and activation-time scheduling. Rather than treating routing and scheduling separately, the proposed framework evaluates candidate routes through their scheduling consequences, thereby generating solutions that are consistent with field operational requirements.
	
	This study also represents an early attempt to apply MCTS to the multi-vibrator routing and activation-time scheduling problem in vibroseis acquisition. Several limitations remain. First, the experimental results indicate that the quality of the clustering stage is still influenced by depot locations and the spatial distribution of source points, which may affect subsequent routing performance. Second, the current MCTS procedure relies on repeated local search and scheduling evaluation, which may limit its scalability in highly dynamic scenarios. Future research will focus on improving the robustness of the clustering strategy, especially under irregular depot layouts and nonuniform source point distributions. In addition, learning-based policies, such as neural construction heuristics or reinforcement learning models, will be investigated to accelerate local route generation and enhance adaptability across different operational scenarios.

	\printcredits
	
	\section*{Declaration of competing interest}
	The authors declare that they have no known competing financial interests or personal relationships that could have appeared to influence the work reported in this paper.
	
	\section*{Data availability}
	Data will be made available on request.
	
	\section*{Funding information}
	This research was supported by the National Natural Science Foundation of China (Nos. 12671634, 12371512).

	\bibliographystyle{cas-model2-names}
	
	\bibliography{cas-refs}
	
	
	
\end{document}